\documentclass{article}

\usepackage[T1]{fontenc}
\usepackage{microtype}
\usepackage{graphicx}
\usepackage{subcaption}
\usepackage{booktabs}
\usepackage{multirow}
\usepackage{longtable}
\usepackage{hyperref}

\usepackage[preprint]{icml2026}
\makeatletter
\renewcommand{\Notice@String}{}
\makeatother

\usepackage{amsmath}
\usepackage{amssymb}
\usepackage{mathtools}
\usepackage{amsthm}
\usepackage{xspace}
\usepackage{tikz}
\usetikzlibrary{arrows.meta,positioning,fit,calc}

\usepackage[capitalize,noabbrev]{cleveref}

\newcommand{\sys}{CrossReplay\xspace}

\definecolor{cblue}{HTML}{0072B2}
\definecolor{horange}{HTML}{D55E00}

\newcommand{\sourceReplay}{Source Replay\xspace}
\newcommand{\targetReplay}{Target Replay\xspace}
\newcommand{\sourceReplayHead}{\shortstack{Source\\Replay}}
\newcommand{\targetReplayHead}{\shortstack{Target\\Replay}}
\newcommand{\scoreDelta}{\ensuremath{\Delta}\xspace}

\newcommand{\fwd}{4B$\rightarrow$9B\xspace}
\newcommand{\bwd}{9B$\rightarrow$4B\xspace}

\newcommand{\vt}{VT\xspace}
\newcommand{\cwe}{CWE\xspace}
\newcommand{\niah}{NIAH\xspace}
\newcommand{\qaone}{QA1\xspace}

\newcommand{\para}[1]{\textbf{#1}\hspace{0.4em}}



\icmltitlerunning{CrossReplay: Prefix Caching Across Hybrid Language Models}

\begin{document}

\twocolumn[
  \icmltitle{CrossReplay: Prefix Caching Across Hybrid Language Models}

  \icmlsetsymbol{equal}{*}
  \icmlsetsymbol{intern}{\ensuremath{\dagger}}
  \icmlsetsymbol{corresponding}{\ensuremath{\ddagger}}

  \begin{icmlauthorlist}
    \icmlauthor{Zimo Zhang}{zju,teleai,equal,intern}
    \icmlauthor{Yirui Liu}{teleai,equal}
    \icmlauthor{Zhan Qin}{zju}
    \icmlauthor{Jiawei Shao}{teleai}
    \icmlauthor{Kui Ren}{zju}
    \icmlauthor{Xuelong Li}{teleai,corresponding}
  \end{icmlauthorlist}

  \icmlaffiliation{zju}{The State Key Laboratory of Blockchain and Data Security, Zhejiang University}
  \icmlaffiliation{teleai}{Institute of Artificial Intelligence, China Telecom (TeleAI)}
  \expandafter\gdef\csname icmlcorrespondingauthor@text\endcsname{Xuelong Li}

  \icmlkeywords{prefix caching, hybrid language models, cross-model cache transfer, linear attention, LLM serving}

  \vskip 0.3in
]

\printAffiliationsAndNotice{%
  \raggedright
  \icmlEqualContribution\par
  \textsuperscript{\ensuremath{\dagger}}Work was done during an internship at TeleAI.\par
  \textsuperscript{\ensuremath{\ddagger}}Corresponding author.\par
}

\begin{abstract}
  In multi-agent workflows, transferring internal states during cross-model
  communication can spare the receiving model from repeating prefill over
  context already processed by the sender. For hybrid models, however, existing transfer methods require recurrent states that may be unavailable at intermediate prefix boundaries.
  We present \sys, to our knowledge the first framework for cross-model
  prefix caching in hybrid models that reconstructs the recurrent cache on
  demand at matched prefix boundaries without stored checkpoints.
  \sys exploits heterogeneity in model computational cost and task accuracy
  by jointly designing what to transfer and where to reconstruct.
  \sourceReplay replays sparse hidden anchors on the source model, then
  transfers and maps the resulting recurrent cache state. \targetReplay
  transfers the selected anchors, maps them into the target model's hidden
  space, and replays them on the target. Across seven long-context tasks on
  Qwen3.5 4B$\leftrightarrow$9B, the two paths achieve median utility of
  98.8--99.8\% for \fwd and 94.5\% for \bwd relative to full target prefill.
  With source caches available, reconstruction of synthetic 64K-token
  prefixes achieves 91--98$\times$ and 68--73$\times$ speedups in cache-ready
  latency over target prefill in the two directions, respectively.
\end{abstract}

\section{Introduction}
\label{sec:intro}

LLM-based applications are evolving beyond standalone question answering toward increasingly complex, agentic workflows~\citep{wu2023autogen,hong2024metagpt,li2024llmmassurvey}. In these workflows, multiple agents, potentially powered by different language models, collaborate to accomplish long-horizon tasks such as software engineering, scientific research, and data analysis~\citep{wu2023autogen,hong2024metagpt,wang2024moa}. When collaboration involves multiple language models, effective cross-model communication becomes essential~\citep{an2026aiflow,shao2026aiflowedge,chen2026gvc}.

While text provides a common interface across different language models, it has two inherent limitations as a communication medium. First, converting internal representations into discrete text tokens inevitably loses information encoded in the models' internal states, limiting the richness and fidelity of information exchange~\citep{fu2026c2c,zou2026latentmas}. Second, text-based communication requires receiving models to prefill the exchanged messages, incurring redundant computation to re-encode information already processed by the sender~\citep{liu2026droidspeak,zou2026latentmas}. To address these limitations, recent studies have explored communication beyond text by directly sharing models' internal states, offering a promising alternative for more information-rich and computationally efficient communication across models~\citep{ramesh2025communicating,fu2026c2c,shi2026kvcomm}.

Unlike text, which provides a general interface across models, inner states are inherently model-dependent. Consequently, inner-state communication needs to account for the evolution of model architectures and the heterogeneity of collaborating models. Prior work has explored internal-state communication and reuse in conventional full-attention Transformers~\citep{fu2026c2c,zou2026latentmas,liu2026droidspeak,heo2026closedform,lee2026mot,castin2026kvlingo,yun2026heterofold}. More recent work has extended this paradigm to hybrid architectures by incorporating linear-attention states and exploring state transfer across model scales~\citep{liao2026hylamas,cai2026hst}. However, existing approaches to cross-scale state transfer in hybrid models primarily focus on state handoff, where the receiving model continues from the transferred state~\citep{villani2026latentport,qu2026cachebridge,cai2026hst}. The sharing and reuse of intermediate prefix states across hybrid models of different scales remains underexplored.

\begin{figure*}[t]
  \centering
  \includegraphics[width=\textwidth]{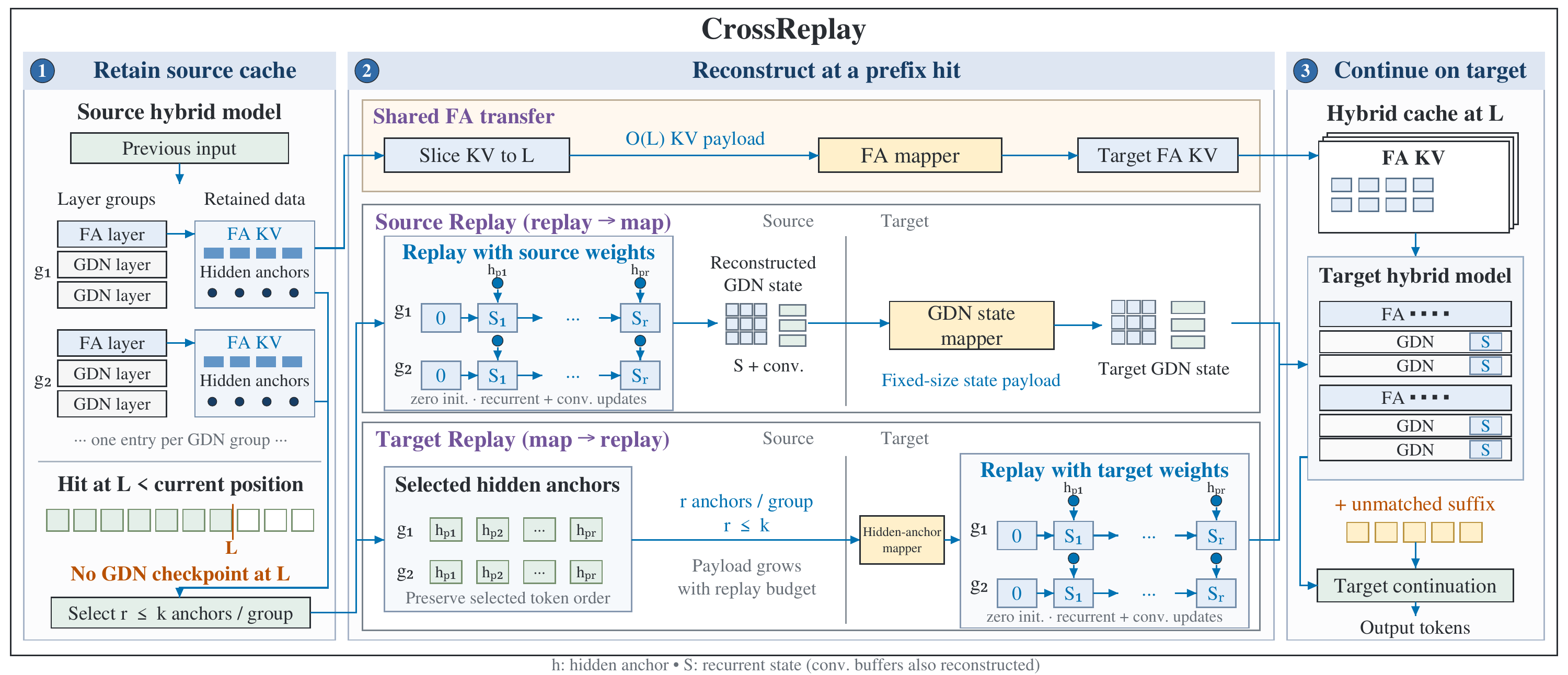}
  \caption{\sys overview. The source retains full-attention keys and values
    (FA KV) and sparse group-entry hidden anchors. The matched boundary has
    no stored Gated DeltaNet (GDN) checkpoint. Both paths share the FA
    transfer, whose cost grows with the prefix length $L$, and replay up to
    $k$ positions per group. \sourceReplay replays on the source model, then
    transfers and maps the resulting fixed-size GDN state. \targetReplay
    transfers the selected anchors, maps them into the target model's hidden
    space, and replays them on the target.}
  \label{fig:overview}
\end{figure*}

To close this gap, we propose \sys, a framework for reusing intermediate
prefix states across hybrid language models of different scales.
\textbf{Our key insight is that cross-model communication should exploit both
the distinct properties of intermediate states and model heterogeneity,
not just bridge differences in representation.}
Drawing on these state properties, we introduce hidden-state replay into
cross-model communication to reconstruct missing states at intermediate
prefix boundaries where no recurrent checkpoint was stored.
Model heterogeneity, in turn, can shape how reconstruction strategies compare
in terms of computation, storage, and communication costs as well as task
utility. These differences motivate jointly choosing what to transfer and
where to reconstruct the missing state, with the preferred choice depending
on the switching direction and task.

\sys provides two reconstruction paths that use the source model's retained
FA KV and hidden anchors, the stored hidden states used to replay groups of
GDN layers (\cref{fig:overview}). \sourceReplay replays the selected anchors
on the source model to reconstruct the GDN memory matrices and convolution
buffers, then transfers and maps these states to the target model's
representation. \targetReplay transfers the selected anchors, maps them
into the target model's hidden space, and replays them on the target.
For a given model pair, transfer and mapping costs in the GDN branch are
fixed for \sourceReplay and grow with the anchor count for \targetReplay.
Replay computation in both paths depends on the anchor count and the
computational cost of the model performing it. Together, these differences
make reconstruction cost depend on the replay budget and the source--target
model pair. Both paths combine the resulting target GDN state with mapped
FA KV to form the target model's hybrid cache at the matched prefix boundary.

We evaluate both directions of Qwen3.5 4B$\leftrightarrow$9B on seven
long-context tasks with prefixes of 8K to 64K tokens. Both paths stay close
to the task utility of a full target prefill. Their median utility across
conditions is 98.8--99.8\% of full prefill for \fwd and 94.5\% for \bwd. With
the source cache available, the target cache of a synthetic 64K-token prefix
is ready 91--98$\times$ (\fwd) and 68--73$\times$ (\bwd) faster than
recomputing it by target prefill. The preferable path depends on the
switching direction and the task. Replaying on the smaller model is faster
in every timed condition. This favors \sourceReplay for \fwd and
\targetReplay for \bwd.
For \fwd the faster path is also never significantly lower in utility,
whereas for \bwd the higher-utility path changes with the task. Path selection should therefore jointly consider reconstruction cost and task utility.

Our contributions are as follows.
\begin{itemize}
  \setlength{\itemsep}{1pt}
  \item \textbf{Cross-model prefix caching for hybrid models.} To the best of
        our knowledge, we present the first approach to cross-model prefix
        caching for attention--recurrent hybrid language models that
        reconstructs the recurrent cache on demand at a matched boundary
        without a stored checkpoint.
  \item \textbf{A framework for joint utility and efficiency design.}
        We propose a reconstruction framework that accounts for cross-model
        heterogeneity in representations, computational costs and task
        capabilities. \sourceReplay and \targetReplay expose a choice of
        what to transfer and where to replay, so the choice can account for
        model direction and task utility.
  \item \textbf{Experimental validation of cross-model prefix reuse.}
        On seven long-context tasks with Qwen3.5 4B$\leftrightarrow$9B, the two
        paths achieve median utility of 98.8--99.8\% of full target prefill
        for \fwd and 94.5\% for \bwd. With the source cache available,
        reconstruction of a synthetic 64K-token prefix is 91--98$\times$
        faster than target prefill for \fwd and 68--73$\times$ for \bwd,
        measured by cache-ready latency.
\end{itemize}

\section{Background and Motivation}
\label{sec:background}

\subsection{Cache State of a Hybrid Model}
\label{sec:bg:state}

A hybrid language model combines full-attention (FA)
layers~\citep{vaswani2017attention} with linear-time sequence
mixers~\citep{katharopoulos2020linear,gu2024mamba,dao2024mamba2,yang2024gla,yang2024deltarule}.
The linear-time layers reduce the cost of processing long contexts, while
the FA layers support precise
retrieval~\citep{de2024griffin,lieber2024jamba,ren2025samba,li2025minimax01,kimi2025linear}.
Processing a prefix $x_{1:L}$ leaves two kinds of cache state with different
access properties.

\para{Token-indexed state.} Each FA layer stores a key and a value for every
token. This KV cache grows linearly with $L$ and preserves a separate entry
for each position. The cache for an earlier boundary $L'<L$ is obtained by
keeping the first $L'$ entries.

\para{Recurrent state.} A recurrent layer compresses the prefix into a state
that is updated in place. For example, each Gated DeltaNet (GDN)
head~\citep{yang2025gdn} maintains a memory matrix. With key $k_t$, value
$v_t$, decay gate $\alpha_t$ and write gate $\beta_t$, its update is
\begin{equation}
  S_t = \alpha_t S_{t-1} + \beta_t\,(v_t - \alpha_t S_{t-1} k_t)\,k_t^{\top}.
  \label{eq:gdn}
\end{equation}
The state depends on the history but has a size independent of the prefix
length. A GDN layer also keeps a short convolution buffer of lagged inputs.
These states overwrite their predecessors, so their current contents cannot
be sliced to recover an earlier boundary. We call a saved copy of the
recurrent memory and convolution buffers across layers a \emph{checkpoint}.

\subsection{Cross-Model Cache Mapping}
\label{sec:bg:mapping}

Let a source model $\mathcal{S}$ hold a cache and a target model
$\mathcal{T}$ receive a request sharing the prefix $x_{1:L}$. Reusing the
source computation requires converting its cache into a representation that
the target can use. Even when their cache shapes match, different model
weights encode the same tokens in different representation spaces.

For FA layers, cross-model reuse aligns or maps source KV entries to target
KV representations, sometimes with partial
recomputation~\citep{liu2026droidspeak,fu2026c2c,heo2026closedform,li2026universal,qu2026cachebridge}.
After choosing corresponding source and target layers and heads, a mapper
produces approximate target keys and values,
$\hat K^{\mathcal{T}}=f_K(K^{\mathcal{S}})$ and
$\hat V^{\mathcal{T}}=f_V(V^{\mathcal{S}})$.
For example, affine maps fit on paired representations can translate these
features across models~\citep{heo2026closedform}. The converted entries serve
as the target's attention memory, avoiding a full target prefill of the
shared prefix. Their usefulness depends on the quality of the approximation.

Because FA entries remain addressable by token position, the source cache
can first be sliced to a historical boundary and then mapped. Thus FA
transfer has an available source representation wherever the prefix cache
supports a match. Hybrid transfer must additionally supply the target's
recurrent memory and convolution buffers. Existing methods map these states
as well~\citep{villani2026latentport,qu2026cachebridge,cai2026hst}, but doing
so requires the corresponding source states to be available.

\subsection{The Cross-Model Gap}
\label{sec:bg:gap}

\para{Hits at Historical Boundaries.} A later request may share only part of
a cached history, for example when an agent branches from an earlier step.
The matched boundary $L$ then precedes the source's current position. Its FA
entries remain available, but the recurrent state $S_L$ may have been
overwritten. Serving systems retain checkpoints at selected
positions~\citep{pan2025marconi,shirokikh2026sparse,sglang2026unified,pan2026histate,liou2026replayssm},
yet storing a complete state at each supported boundary consumes additional
memory. Without a checkpoint at the hit, the missing state must be
reconstructed before the hybrid cache can be reused.

\para{Same-model reconstruction.} SuffixReplay~\citep{liu2026suffixreplay}
avoids dense checkpoints by exploiting the attenuation of older inputs in
the recurrent dynamics. It divides consecutive GDN layers between FA layers
into \emph{groups} and retains input hidden states at each \emph{group entry}
as sparse \emph{anchors}. For a group $g$, replaying recent anchors
approximates its state at the hit boundary:
\begin{equation}
  S_L^{(g)} \approx \mathrm{Replay}_g\bigl(h^{(g)}_{p_1},\dots,h^{(g)}_{p_k}\bigr),
  \;\; p_1<\dots<p_k\le L .
  \label{eq:replay}
\end{equation}
Each group receives its own stored inputs, so replay does not execute the
intervening FA layers. Its work depends on the number $k$ of replayed
positions per group rather than the full prefix length $L$. When the first
group takes token embeddings as input, those inputs can be regenerated
from token IDs without storing hidden anchors for that group.

\para{Reconstruction across models.} Cross-model state mapping assumes
that the required source state is available, while SuffixReplay reconstructs
state within the model that produced the anchors. These limitations motivate
reconstructing a target cache from the representations retained by the
source, even when no recurrent checkpoint exists at the matched boundary.
Across heterogeneous models, this requires jointly deciding what to transfer
and where to reconstruct, with both target-model task utility and
reconstruction efficiency in mind.

\section{\sys Design}
\label{sec:design}

\sys turns the cache that a source model retains for a prefix into a target
cache for the same boundary, even without a recurrent checkpoint retained
there. Its two paths share a source representation and an FA path and differ
in how they build the target's GDN state. \sourceReplay replays anchors
on the source model at a prefix hit, then transfers and maps the reconstructed
GDN state. \targetReplay transfers the anchors, maps them into the target's
hidden space, and replays them with the target's weights.

\subsection{Shared Source Representation}
\label{sec:design:source}

We consider model pairs with aligned token positions, corresponding FA
layers and GDN groups, and matching recurrent-state shapes and convolution
layouts. The source keeps FA KV entries, group-entry hidden anchors at
selected positions, and token IDs. It keeps no recurrent checkpoint for the
boundaries that \sys serves. The first group takes token embeddings, which
can be regenerated from token IDs; let $G$ denote the number of remaining
group entries whose anchors are stored and mapped. This follows the anchor
representation of SuffixReplay~\citep{liu2026suffixreplay}, so anchors kept
for same-model reuse can also serve another model.

On a hit at boundary $L$, \sys selects up to $k$ anchor positions
$P=\{0\le p_1<\dots<p_r<L\}$, $r\le k$, per group according to a
\emph{geometry}. Positions are zero-based. With \emph{tail}, $P$ is a
contiguous suffix ending at $L-1$; reuse requires that the required suffix
remain in the retained window. With \emph{page}, the source retains anchors
near each page boundary, and $P$ contains the last $k$ available positions
before $L$. Short prefixes use all available anchors when fewer than $k$
exist. Replay preserves their order without computing intervening updates,
so the covered span is not the replay count. Both paths use the same $P$,
which isolates reconstruction order at a given $(L,k,\text{geometry})$.
Concrete retention layouts and storage costs are given in
\cref{app:protocol:anchors}.

\subsection{Shared FA Path}
\label{sec:design:fa}

Both paths handle the FA cache identically. The source slices and packs the
keys and values of the first $L$ positions at each FA layer and transfers
them to the target device. For each corresponding layer, separate affine
maps convert source keys and values to the target's representation space.
The maps are calibrated offline on paired source and target representations
and remain fixed at serving time. The converted keys and values are
compatible with the target's representation and positional encoding at the
original token positions and are installed as its FA cache.

This path costs $O(L)$ in transfer, computation and installation. For a
fixed replay budget, it is the only part of cache reconstruction whose cost
grows with the prefix length. Calibration and storage precisions are given in
\cref{app:protocol:numerical}.

\subsection{Source Replay}
\label{sec:design:c}

\para{Source replay.} For each group, the source runs its GDN layers
over the selected anchors, starting from zero recurrent memory matrices and
zero convolution buffers. The first group is replayed from the source's
token embeddings. Together, the final memory matrices and convolution buffers
form an approximate reconstructed source GDN state at the matched boundary.

\para{GDN state mapper.} The source transfers the reconstructed GDN state for mapping. Each
memory matrix $S\in\mathbb{R}^{d_v\times d_k}$ of each layer and head, with
value dimension $d_v$ and key dimension $d_k$, is mapped by a two-sided
affine transform,
\begin{equation}
  \hat S^{\mathcal{T}} = A\,(S^{\mathcal{S}} - \mu_{\mathcal{S}})\,B^{\top} + \mu_{\mathcal{T}},
  \label{eq:ckpt-map}
\end{equation}
with $A\in\mathbb{R}^{d_v\times d_v}$,
$B\in\mathbb{R}^{d_k\times d_k}$ and mean matrices
$\mu_{\mathcal{S}},\mu_{\mathcal{T}}\in\mathbb{R}^{d_v\times d_k}$ specific
to that layer and head. The convolution buffer is converted by a structured
affine map. The mapped memory matrices and
convolution buffers are installed in the target's GDN cache.

For a fixed model pair, \sourceReplay transfers a reconstructed GDN state
whose size and mapping cost do not depend on $k$ or $L$. The truncation error of \cref{eq:replay}
arises in the source's dynamics and is carried through the mapper.

\subsection{Target Replay}
\label{sec:design:h}

\para{Hidden-anchor mapper.} Let $d_{\mathcal{S}}$ and $d_{\mathcal{T}}$ denote the
source and target hidden widths. For each of the $G$ mapped group entries,
the source gathers the selected anchors
$H^{\mathcal{S}}_g\in\mathbb{R}^{r\times d_{\mathcal{S}}}$ and transfers them.
The target applies a rectangular affine map per group entry,
\begin{equation}
  \hat H^{\mathcal{T}}_g = H^{\mathcal{S}}_g W_g + b_g,
  \qquad W_g\in\mathbb{R}^{d_{\mathcal{S}}\times d_{\mathcal{T}}}.
  \label{eq:hid-map}
\end{equation}
The bias $b_g\in\mathbb{R}^{d_{\mathcal{T}}}$ is shared across the $r$ rows.

\para{Target replay.} Starting from zero recurrent and convolution states,
the target runs the GDN layers of each group over
$\hat H^{\mathcal{T}}_g$, and over its own token embeddings for the first
group, and installs the resulting state.

\targetReplay moves $G\,r\,d_{\mathcal{S}}$ scalar values, and its mapper cost
grows with the number $r$ of selected positions, bounded by the budget $k$. The
final state is produced by the target's own GDN weights, but from inputs that
carry the mapping error through the update of \cref{eq:gdn}. All mappers are
obtained offline and fixed at serving time.
The GDN state mapper is fitted on full source and target states and then
applied to the replayed source state. Hidden-anchor mappers minimize regularized
entry-wise squared error, independently for each direction, geometry, budget
and group. Calibration protocols, model selection and evaluation isolation are
detailed in \cref{app:protocol}.

\subsection{Cost Model}
\label{sec:design:cost}

Equal cache shapes do not imply equal replay costs: replay executes hidden
projections and MLPs whose computation depends on model width. We instantiate
the compute and transfer costs for our Qwen3.5 4B/9B pair
(\cref{tab:models}). The formulas below assume a full budget, $r=k$; for
short prefixes with fewer anchors, replace $k$ by the actual count $r$.
Compute estimates count the dominant matrix products, with the cost
breakdown in \cref{app:cost}.

\para{Compute.} A GDN layer with its MLP costs $f(d,m)=2d\cdot16448+6dm$
floating-point operations (FLOPs) per position, where $16448$ sums the output
widths of its projections. Replaying $k$ positions through 24 layers costs
$R(k)=24\,k\,f(d,m)$: $R_{4\mathrm{B}}(k)\approx5.42k$ and
$R_{9\mathrm{B}}(k)\approx10.48k$ GFLOPs. The hidden-anchor mapper costs
$M_{\mathrm{tgt}}(k)\approx 14\,k\,d_{\mathcal{S}}d_{\mathcal{T}}\approx0.147k$
GFLOPs in either direction, and the GDN state mapper
$M_{\mathrm{src}}\approx6.64$ GFLOPs regardless of $k$. Using $\mathrm{src}$ for \sourceReplay and
$\mathrm{tgt}$ for \targetReplay, the paths therefore cost
\begin{equation}
  F_{\mathrm{src}}(k)=R_{\mathcal{S}}(k)+M_{\mathrm{src}},
  \quad
  F_{\mathrm{tgt}}(k)=M_{\mathrm{tgt}}(k)+R_{\mathcal{T}}(k).
  \label{eq:cost}
\end{equation}
In both directions the path that replays on the 4B model needs roughly half
the operations at every budget we evaluate (\cref{tab:cost}), because the
replay term dominates both mappers.

\begin{table}[t]
  \caption{Analytic cost of the GDN branch of each path, from dominant matrix
    products only; lower compute per direction in bold. Transfer for
    \targetReplay depends on the source width. The shared FA path is excluded.}
  \label{tab:cost}
  \centering
  \small
  \setlength{\tabcolsep}{2.9pt}
  \begin{tabular}{r rr rr rrr}
\toprule
 & \multicolumn{4}{c}{Compute (GFLOPs)} & \multicolumn{3}{c}{GDN transfer (MiB)} \\
\cmidrule(lr){2-5}\cmidrule(lr){6-8}
 & \multicolumn{2}{c}{4B$\rightarrow$9B} & \multicolumn{2}{c}{9B$\rightarrow$4B} & \multicolumn{2}{c}{\targetReplay} & \\
\cmidrule(lr){2-3}\cmidrule(lr){4-5}\cmidrule(lr){6-7}
$k$ & \sourceReplayHead & \targetReplayHead & \sourceReplayHead & \targetReplayHead & 4B src & 9B src & \sourceReplayHead \\
\midrule
16 & \textbf{93.3} & 170.1 & 174.3 & \textbf{89.0} & 0.55 & 0.88 & 49.5 \\
64 & \textbf{353.4} & 680.2 & 677.5 & \textbf{356.2} & 2.19 & 3.50 & 49.5 \\
256 & \textbf{1393.8} & 2720.9 & 2689.9 & \textbf{1424.7} & 8.75 & 14.00 & 49.5 \\
\bottomrule
\end{tabular}

\end{table}

\para{Transfer.} \targetReplay transfers $0.034k$\,MiB from a 4B source and
$0.055k$\,MiB from a 9B source; \sourceReplay transfers 49.5\,MiB. The anchors
are the smaller object up to $k^{*}\approx1448$ for \fwd and
$k^{*}\approx905$ for \bwd, beyond the budgets we evaluate. For \fwd, the
lower compute (\sourceReplay) and the smaller transfer (\targetReplay) thus point to
different paths, while for \bwd \targetReplay has both.

\para{Latency.} The time until the target cache is ready decomposes as
\begin{equation}
  T_{p}(L,k)\approx T_{\mathrm{FA}}(L)+T_{\mathrm{GDN},p}(k),
  \quad p\in\{\mathrm{src},\mathrm{tgt}\},
  \label{eq:latency}
\end{equation}
where the first term is shared. A longer prefix thus makes either path more
attractive relative to recomputing the prefill and dilutes the relative
difference between the paths. This model counts matrix products only and ignores fixed per-call overheads,
so it predicts which path is cheaper but not by how much
(\cref{sec:eval:stages}), and it says nothing about task quality
(\cref{sec:eval:utility}).

\section{Evaluation}
\label{sec:eval}

We evaluate the task utility of both paths (\cref{sec:eval:utility}), their
speedup over target prefill (\cref{sec:eval:speedup}), and how the two
measurements bear on path choice (\cref{sec:eval:choice,sec:eval:stages}).

\subsection{Setup}
\label{sec:eval:setup}

\para{Models.} We transfer between Qwen3.5-4B and
Qwen3.5-9B~\citep{qwen2026qwen35,qwen2026qwen35models} in both directions,
\fwd and \bwd. Both models stack eight repetitions of three GDN layers
followed by one FA layer. Their hidden and MLP widths differ, but their cache
states have the same shape (\cref{tab:models}). Across the eight FA layers,
the BF16 KV cache occupies 32\,KiB per token. The GDN state across all 24
layers occupies 49.5\,MiB: 48\,MiB of FP32 memory matrices and 1.5\,MiB of
BF16 convolution buffers (\cref{app:cost}).

\begin{table}[t]
  \caption{Qwen3.5 parameters used in this paper. The cache state has the same
    shape in both models; the hidden and MLP widths differ.}
  \label{tab:models}
  \centering
  \small
  \setlength{\tabcolsep}{5pt}
  \begin{tabular}{lrr}
    \toprule
    & 4B & 9B \\
    \midrule
    Hidden width $d$ & 2560 & 4096 \\
    MLP width $m$ & 9216 & 12288 \\
    GDN / FA layers & 24 / 8 & 24 / 8 \\
    GDN groups (mapped entries) & 8 (7) & 8 (7) \\
    Memory matrices per GDN layer & \multicolumn{2}{c}{$32\times128\times128$} \\
    Convolution buffer per GDN layer & \multicolumn{2}{c}{$8192\times4$} \\
    FA KV heads $\times$ head width & \multicolumn{2}{c}{$4\times256$} \\
    \bottomrule
  \end{tabular}
\end{table}

\para{Paths and tasks.} We run \sourceReplay and \targetReplay with budgets
$k\in\{16,64,256\}$ and both geometries, using one numerical implementation
(\cref{app:protocol:anchors,app:protocol:numerical}). Quality is measured on seven long-context tasks:
variable tracking (\vt; 8K--64K tokens), common-word extraction (\cwe), needle
retrieval (\niah) and question answering (\qaone), each at 8K and 16K, in the
style of RULER~\citep{hsieh2024ruler}; and
NarrativeQA~\citep{kocisky2018narrativeqa} (16K--64K),
HotpotQA~\citep{yang2018hotpotqa} (16K) and GovReport~\citep{huang2021efficient} (32K) in the style of
LongBench~\citep{bai2024longbench}. This gives 15 task--length combinations
per direction with 200 records each.
These are frozen local RULER-style JSONL tasks and LongBench-format snapshots,
identified by file hashes in the run configuration. We score \vt, \cwe and \niah by case-insensitive
reference-string recall, and \qaone by any-reference string matching.
NarrativeQA and HotpotQA use normalized token F1, taking the maximum over
references; GovReport uses ROUGE-L F-measure. The frozen scorer includes a
whitespace-token LCS fallback if the \texttt{rouge} scorer fails.

\para{Quality protocol.} For each record, \sys builds the target cache from
the source's cache of the prefix, and the target generates freely from it.
\emph{Full} denotes the target model after its own prefill of the same input.
We report \emph{utility}, the mean task score of a method as a percentage of
the mean score of Full. The grid has $2\times15\times2\times3=180$ paired
conditions, 360 method cells and 72{,}000 generations. We compare the paths
using the paired score difference \scoreDelta, computed as the \targetReplay
task score minus the \sourceReplay task score on each input. The 95\% bootstrap
interval is clustered by input (10{,}000 resamples) and uncorrected for
multiple comparisons. Both models share one GPU, with batch size 1.

\para{Efficiency protocol.} We measure \emph{cache-ready latency}: the time
from a cache hit until the target's FA and GDN caches are installed. It covers
extraction, packing, GPU-to-GPU transfer, mapping, replay and installation, and
excludes the source's original prefill, model loading and tokenization. Source
and target run on separate GPUs; we report medians over 50 timed repetitions
after 10 warm-up runs. Timing covers 48 conditions on synthetic
prefixes (2 directions, 4 lengths, 3 budgets, 2 geometries), whose FA entries
and anchors are random tensors of the right shape, and 240 conditions on real
\vt inputs (five per length). The baseline is \emph{target prefill}: a forward
pass of the target model from an empty cache until its KV and GDN state is
ready (5 warm-up and 10 timed repetitions), measured for the synthetic
prefixes only. Efficiency runs use pairs of NVIDIA H100 80GB HBM3 GPUs with NVLink and
peer-to-peer access enabled, one model per GPU (TP=1). The recorded stack is
Python 3.11.15, PyTorch 2.9.1+cu129, Transformers 5.16.1, Triton 3.5.1 and
flash-linear-attention 0.5.2, with NVIDIA driver 590.48.01.

\para{Scope.} Quality and latency come from different deployments and
inputs. We join them by (direction, nominal $L$, geometry, $k$), so the 180
quality conditions map onto 48 timing conditions, and a latency ratio does
not describe the inputs behind a quality score (\cref{app:protocol}).

\subsection{Task Utility of the Two Paths}
\label{sec:eval:utility}

\begin{table*}[t]
  \caption{Representative conditions. Utility is the mean task score as a
    percentage of Full. \scoreDelta is the paired difference in score points (0--100
    scale) with its 95\% interval; the last column names the higher-scoring
    path when the interval excludes zero (``n.s.'' otherwise, which does not
    imply equivalence). Latency is the median on the synthetic prefix with the
    same direction, $L$, geometry and $k$. Bold marks the higher utility and
    the lower latency.}
  \label{tab:representative}
  \centering
  \small
  \begin{tabular}{llrrrrrrr}
\toprule
 & & & \multicolumn{2}{c}{Utility (\% Full)} & & \multicolumn{2}{c}{Cache-ready (ms)} & \\
\cmidrule(lr){4-5}\cmidrule(lr){7-8}
Direction & Task / $L$ / geometry & $k$ & \sourceReplayHead & \targetReplayHead & \scoreDelta\ [95\% CI] & \sourceReplayHead & \targetReplayHead & Quality \\
\midrule
4B$\rightarrow$9B & QA1 / 16K / tail & 16 & \textbf{95.91} & 83.63 & $-10.5$ [$-15.5$, $-5.5$] & \textbf{14.20} & 16.27 & \sourceReplay \\
4B$\rightarrow$9B & QA1 / 16K / tail & 64 & \textbf{95.32} & 85.96 & $-8.0$ [$-12.0$, $-4.0$] & \textbf{15.41} & 16.69 & \sourceReplay \\
4B$\rightarrow$9B & QA1 / 16K / tail & 256 & \textbf{95.91} & 88.30 & $-6.5$ [$-10.5$, $-3.0$] & \textbf{16.80} & 19.15 & \sourceReplay \\
4B$\rightarrow$9B & CWE / 16K / tail & 64 & \textbf{99.90} & 95.85 & $-4.0$ [$-7.0$, $-1.6$] & \textbf{15.41} & 16.69 & \sourceReplay \\
4B$\rightarrow$9B & VT / 64K / tail & 64 & \textbf{99.90} & 99.30 & $-0.6$ [$-1.7$, $+0.1$] & \textbf{34.41} & 35.67 & n.s. \\
\midrule
9B$\rightarrow$4B & VT / 16K / tail & 16 & 94.16 & \textbf{99.70} & $+5.5$ [$+2.0$, $+9.0$] & 15.57 & \textbf{14.82} & \targetReplay \\
9B$\rightarrow$4B & VT / 16K / tail & 64 & 78.05 & \textbf{100.70} & $+22.5$ [$+17.0$, $+28.5$] & 16.85 & \textbf{15.42} & \targetReplay \\
9B$\rightarrow$4B & VT / 32K / page & 64 & 88.47 & \textbf{103.74} & $+14.7$ [$+10.0$, $+19.8$] & 23.16 & \textbf{21.78} & \targetReplay \\
9B$\rightarrow$4B & QA1 / 16K / tail & 64 & \textbf{98.22} & 89.94 & $-7.0$ [$-12.0$, $-2.5$] & 16.85 & \textbf{15.42} & \sourceReplay \\
9B$\rightarrow$4B & QA1 / 16K / tail & 256 & \textbf{99.41} & 92.90 & $-5.5$ [$-9.5$, $-2.0$] & 18.71 & \textbf{17.38} & \sourceReplay \\
9B$\rightarrow$4B & CWE / 16K / tail & 16 & 88.27 & \textbf{93.96} & $+5.7$ [$+1.7$, $+9.9$] & 15.57 & \textbf{14.82} & \targetReplay \\
9B$\rightarrow$4B & CWE / 16K / tail & 64 & \textbf{97.13} & 93.30 & $-3.8$ [$-6.3$, $-1.3$] & 16.85 & \textbf{15.42} & \sourceReplay \\
9B$\rightarrow$4B & NarrativeQA / 32K / tail & 64 & 89.29 & \textbf{93.89} & $+1.3$ [$-0.6$, $+3.2$] & 23.13 & \textbf{21.72} & n.s. \\
\bottomrule
\end{tabular}

\end{table*}

\para{Both paths have settings close to Full.} For \fwd, \sourceReplay yields
93.10--105.38\% of Full over the 90 conditions (median 99.80\%) and reaches at
least 95\% in 79 of them; \targetReplay yields 83.63--106.04\% (median 98.75\%)
and reaches 95\% in 63. For \bwd the two paths are closer to each other and
further from Full: \sourceReplay spans 78.05--116.16\% (median 94.49\%) and \targetReplay
78.70--119.78\% (median 94.50\%), and each reaches 90\% in 78 of 90
conditions. Utility above 100\% means that the task score exceeded that of
Full, not that the reconstructed state is more exact; the largest values occur
on \vt at 64K for \bwd, where Full itself scores 0.829. Neither path is
lossless across tasks: \cref{tab:representative} includes conditions that
lose more than 10\% of Full.

\begin{table}[t]
  \caption{Outcome of the paired comparison over the 180 conditions (30 per
    row). A path is counted as higher when the 95\% interval of
    \scoreDelta excludes zero.}
  \label{tab:counts}
  \centering
  \small
  \begin{tabular}{lrrrr}
\toprule
Direction & $k$ & \targetReplayHead & \sourceReplayHead & Incl.\ zero \\
\midrule
4B$\rightarrow$9B & 16 & 0 & 12 & 18 \\
4B$\rightarrow$9B & 64 & 0 & 9 & 21 \\
4B$\rightarrow$9B & 256 & 0 & 6 & 24 \\
\quad all budgets & & 0 & 27 & 63 \\
\midrule
9B$\rightarrow$4B & 16 & 8 & 5 & 17 \\
9B$\rightarrow$4B & 64 & 9 & 5 & 16 \\
9B$\rightarrow$4B & 256 & 6 & 4 & 20 \\
\quad all budgets & & 23 & 14 & 53 \\
\bottomrule
\end{tabular}

\end{table}

\para{The better path depends on direction and task.} \Cref{tab:counts}
summarizes the paired comparison; \cref{fig:heatmap} in \cref{app:quality}
shows every condition. For \fwd, \targetReplay is never higher: \sourceReplay is higher in 27 conditions
and the interval includes zero in 63. The 27 concentrate in \cwe (9 of 12
conditions), \qaone (6 of 12), \vt (5 of 24) and \niah (4 of 12). For \bwd the
outcome is split: \targetReplay is higher in 23 conditions, \sourceReplay in 14, and 53
include zero. Here the task decides. \targetReplay is higher in 18 of 24 \vt
conditions, \sourceReplay in 7 of 12 \qaone conditions, and \cwe is divided (\sourceReplay
6, \targetReplay 4). With a 16K prefix, tail geometry and $k=64$, \targetReplay reaches
100.70\% on \vt against 78.05\% for \sourceReplay, while on \qaone \sourceReplay reaches
98.22\% against 89.94\% for \targetReplay (\cref{tab:representative}). The two paths
cannot be ranked by a single quality order.

\para{A larger budget does not guarantee higher quality.} Each path has 60
series over $k$ (one per direction, task, length and geometry). Utility is
non-decreasing from $k=16$ to $64$ to $256$ in 26 of the 60 series for \sourceReplay
and in 34 for \targetReplay, and it is lower at $k=256$ than at $k=16$ in 19 and 11
series respectively. The budget can also reverse the preference. On \cwe at
16K with tail geometry for \bwd, \targetReplay leads at $k=16$ (93.96\% against
88.27\%) and \sourceReplay leads at $k=64$ (97.13\% against 93.30\%) and $k=256$
(98.39\% against 94.21\%). On \vt in the same setting, \sourceReplay drops from
94.16\% at $k=16$ to 78.05\% at $k=64$. For \fwd, the number of conditions in
which \sourceReplay is higher falls from 12 at $k=16$ to 6 at $k=256$ as \targetReplay
recovers on \vt, but the gap on \qaone remains. Geometry interacts with these
effects without a uniform direction. We therefore do not set one quality
threshold or one budget for all tasks.

\subsection{Speedup over Target Prefill}
\label{sec:eval:speedup}

\begin{table*}[t]
  \caption{Cache-ready latency (ms, median over both geometries) on synthetic
    prefixes against target prefill. The faster path is bold; the speedup is
    target prefill divided by the cache-ready latency of that path.}
  \label{tab:speedup}
  \centering
  \small
  \setlength{\tabcolsep}{4.5pt}
  \begin{tabular}{lrr rrr rrr rrr}
\toprule
 & & Target & \multicolumn{3}{c}{$k=16$} & \multicolumn{3}{c}{$k=64$} & \multicolumn{3}{c}{$k=256$} \\
\cmidrule(lr){4-6}\cmidrule(lr){7-9}\cmidrule(lr){10-12}
Direction & $L$ & prefill & \sourceReplayHead & \targetReplayHead & Speedup & \sourceReplayHead & \targetReplayHead & Speedup & \sourceReplayHead & \targetReplayHead & Speedup \\
\midrule
4B$\rightarrow$9B & 8K & 296.6 & \textbf{10.93} & 12.85 & 27.15$\times$ & \textbf{12.12} & 13.52 & 24.46$\times$ & \textbf{13.55} & 15.77 & 21.88$\times$ \\
 & 16K & 624.7 & \textbf{14.21} & 16.27 & 43.96$\times$ & \textbf{15.41} & 16.70 & 40.53$\times$ & \textbf{16.81} & 19.17 & 37.15$\times$ \\
 & 32K & 1339.8 & \textbf{20.59} & 22.51 & 65.06$\times$ & \textbf{21.80} & 22.96 & 61.47$\times$ & \textbf{23.14} & 25.43 & 57.90$\times$ \\
 & 64K & 3241.0 & \textbf{33.19} & 35.24 & 97.64$\times$ & \textbf{34.41} & 35.67 & 94.18$\times$ & \textbf{35.77} & 38.13 & 90.61$\times$ \\
\midrule
9B$\rightarrow$4B & 8K & 207.3 & 12.27 & \textbf{11.56} & 17.93$\times$ & 13.50 & \textbf{12.27} & 16.89$\times$ & 15.43 & \textbf{14.08} & 14.72$\times$ \\
 & 16K & 431.3 & 15.59 & \textbf{14.86} & 29.03$\times$ & 16.84 & \textbf{15.42} & 27.98$\times$ & 18.72 & \textbf{17.39} & 24.80$\times$ \\
 & 32K & 959.9 & 21.95 & \textbf{21.21} & 45.26$\times$ & 23.15 & \textbf{21.75} & 44.13$\times$ & 25.03 & \textbf{23.74} & 40.44$\times$ \\
 & 64K & 2461.7 & 34.63 & \textbf{33.93} & 72.55$\times$ & 35.88 & \textbf{34.46} & 71.44$\times$ & 37.75 & \textbf{36.44} & 67.56$\times$ \\
\bottomrule
\end{tabular}

\end{table*}

With the source cache available (\cref{tab:speedup}), the target cache for a
64K-token prefix is ready in
33.19--35.77\,ms with \sourceReplay for \fwd, against 3241.0\,ms of 9B prefill
(90.61--97.64$\times$), and in 33.93--36.44\,ms with \targetReplay for \bwd,
against 2461.7\,ms of 4B prefill (67.56--72.55$\times$). At 8K the ratios are
21.88--27.15$\times$ and 14.72--17.93$\times$. The ratio grows with $L$
because prefill time grows faster than the shared FA path:
from 8K to 64K the 9B prefill grows 10.9$\times$ and \sourceReplay at $k=16$
grows 3.0$\times$. Raising the budget from 16 to 256 adds about 2.5\,ms to the
faster path at every length.

On the real \vt inputs, cache-ready latency of the faster path stays within
0.7\,ms of the synthetic value (\cref{app:efficiency}), but no prefill
baseline was measured for them, and we do not extrapolate a speedup. All
ratios concern cache-ready computation when the source cache can be reused,
not end-to-end request latency or generation throughput.

\subsection{Choosing a Path}
\label{sec:eval:choice}

\begin{figure*}[t]
  \centering
  \includegraphics[width=\textwidth]{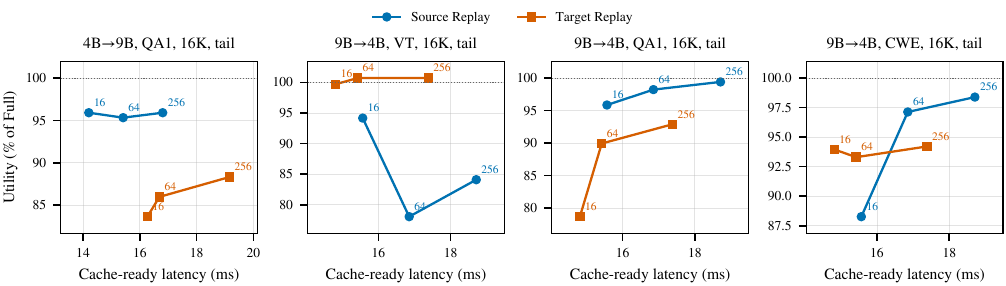}
  \caption{Utility against cache-ready latency at 16K with tail geometry;
    labels give $k$. For \fwd on \qaone, \sourceReplay is faster and higher in
    utility. For \bwd, \targetReplay is always faster; it is higher in utility on \vt,
    lower on \qaone, and on \cwe the order changes with the budget.}
  \label{fig:tradeoff}
\end{figure*}

\para{Direction sets the cost preference.} Replaying on the smaller model is
faster in every timed condition: \sourceReplay for \fwd and \targetReplay for \bwd, in all
48 synthetic and all 240 real-input conditions. This agrees with
\cref{eq:cost}. The gap is modest. For \fwd, \sourceReplay is faster by
1.17--2.36\,ms (3.5--15.0\%); for \bwd, \targetReplay is faster by 0.70--1.42\,ms
(2.0--9.1\%). The relative gap narrows with $L$, as \cref{eq:latency}
predicts: for \fwd at $k=256$ the difference stays at 2.22--2.36\,ms from 8K to
64K, while its share of the latency falls from 14.1\% to 6.2\%.

\para{Task utility decides whether to follow it.} For \fwd the two criteria
agree: \sourceReplay is faster everywhere and is the higher-quality path in every
condition whose interval excludes zero, which makes it the default candidate
in this direction. For \bwd they can disagree. Quality agrees with the latency
preference for \targetReplay in 23 conditions and contradicts it in 14, where \sourceReplay
has the higher score and \targetReplay saves 0.7--1.4\,ms. \Cref{fig:tradeoff} shows
both cases: at 16K, tail and $k=64$, the \bwd cache is ready in 15.42\,ms
(\targetReplay) or 16.85\,ms (\sourceReplay) whatever the task, while the utility order on
\vt is the reverse of that on \qaone. A rule based on model direction alone
therefore fits the latency data but not every task; it is an observation on
this grid and has not been validated as a selection policy on held-out tasks.

\subsection{Where the Time Goes}
\label{sec:eval:stages}

\begin{table}[t]
  \caption{Stage times (ms) of the GDN branch on synthetic prefixes (event
    timing in five diagnostic runs per condition; median over lengths and
    geometries). \emph{GDN} is the whole branch. Stage medians do not sum to
    the cache-ready latency.}
  \label{tab:stages}
  \centering
  \small
  \setlength{\tabcolsep}{3.4pt}
  \begin{tabular}{lr rrr rrr}
\toprule
 & & \multicolumn{3}{c}{\sourceReplay} & \multicolumn{3}{c}{\targetReplay} \\
\cmidrule(lr){3-5}\cmidrule(lr){6-8}
Direction & $k$ & Replay & Map & GDN & Replay & Map & GDN \\
\midrule
4B$\rightarrow$9B & 16 & 5.81 & 0.42 & 7.09 & 7.95 & 0.48 & 9.21 \\
 & 64 & 7.10 & 0.42 & 8.77 & 8.46 & 0.45 & 10.25 \\
 & 256 & 8.47 & 0.42 & 10.15 & 10.30 & 1.03 & 12.29 \\
\midrule
9B$\rightarrow$4B & 16 & 7.18 & 0.43 & 8.49 & 6.60 & 0.39 & 7.88 \\
 & 64 & 8.50 & 0.43 & 10.17 & 7.12 & 0.51 & 8.88 \\
 & 256 & 10.37 & 0.43 & 12.04 & 8.49 & 1.07 & 10.53 \\
\bottomrule
\end{tabular}

\end{table}

\para{The shared FA path dominates long prefixes.} At 64K, packing, transfer
and mapping with installation of the FA cache take about 3.5, 6.1 and 16.6\,ms
in both directions, against 0.5, 0.8 and 2.5\,ms at 8K
(\cref{app:efficiency}). These stages are identical for the two paths, which
is why the path gap shrinks relative to the total as $L$ grows.

\para{Replay location explains the path gap.} \Cref{tab:stages} breaks down
the GDN branch. Replay is its largest stage (5.81--10.37\,ms). At the same
budget and on the same side, replay on the 9B model takes 1.19--1.24$\times$
as long as on the 4B model, and the whole-branch difference between the paths
(0.61--2.14\,ms) matches the path gap of \cref{sec:eval:choice}. The
GDN state mapper costs 0.42--0.43\,ms at every budget; the hidden-anchor mapper
costs 0.39--0.51\,ms up to $k=64$ and 1.03--1.07\,ms at $k=256$, consistent
with a fixed-size and a budget-proportional input. Transferring the reconstructed GDN state takes about 0.2\,ms against less than 0.1\,ms for
the anchors, so the transfer volume does not decide the comparison on a
GPU-to-GPU link.

\para{The cost model gives the sign, not the size.} \Cref{eq:cost} predicts
that replay on the 9B model costs 1.93$\times$ the operations of the 4B model
and that replay grows linearly in $k$. Measured replay grows by only
1.29--1.46$\times$ when the budget grows 16$\times$, so at these budgets
fixed per-call overhead outweighs the matrix products. The model identifies
the cheaper path but overstates the difference. Budgets were timed in separate
executions, so trends across $k$ are descriptive.

\section{Related Work}
\label{sec:related}

\para{Prefix caching within one model.} Serving engines reuse the KV cache of
a shared
prefix~\citep{kwon2023vllm,zheng2024sglang,gim2024promptcache,gao2024cachedattention}
and fuse, compress or stream
it~\citep{yao2025cacheblend,liu2024cachegen,deepseek2026v41flash}, always for
the model that produced it.

\para{Prefix caching for hybrid models.} Marconi~\citep{pan2025marconi}
decides which recurrent checkpoints to admit and evict. Later systems refine
checkpoint placement and
indexing~\citep{shirokikh2026sparse,sglang2026unified}, tier checkpoints
across memory and storage~\citep{pan2026histate}, or shrink
them~\citep{yu2026dasc,anonymous2026hiserve}. Others reconstruct state from
cached inputs: ReplaySSM~\citep{liou2026replayssm} combines a checkpoint with
a buffer of recent inputs, and SuffixReplay~\citep{liu2026suffixreplay}
replays a bounded suffix of sparse anchors without a checkpoint.
\sys adopts the anchors and group-level replay of SuffixReplay and extends
them across models, where the state or the replay inputs must also be
translated and the replay can run on either model.

\para{Cross-model cache transfer.} For attention-only models, a source KV
cache can be reused by a fine-tuned sibling with selective
recomputation~\citep{liu2026droidspeak}, fused into the target's cache by a
learned projector~\citep{fu2026c2c}, or translated between different models by
fitted or learned
maps~\citep{heo2026closedform,li2026universal,lee2026mot,castin2026kvlingo,yun2026heterofold,qu2026cachebridge},
with recomputation of positions that transfer
poorly~\citep{sarkar2026rarecache}; MapFlow reuses attention maps
instead~\citep{jin2026mapflow}, and related work communicates activations or
selected KV between agents~\citep{ramesh2025communicating,shi2026kvcomm}.
These methods concern token-indexed state. For hybrid models,
LatentPort~\citep{villani2026latentport} transfers translated KV with
recurrent and convolution state from Qwen3.5-4B to 9B without target prefix
replay, CacheBridge~\citep[Appendix~C]{qu2026cachebridge} maps memory matrices
and lets the target replay a short token suffix, and HST~\citep{cai2026hst}
hands structured recurrent maps to a larger Qwen3.5 model. All three start
from the source's recurrent state at the handoff boundary. \sys targets
boundaries where that state was never stored, treats the choice between
mapping a state and mapping replay inputs as a design dimension, and evaluates
both transfer directions.

Our affine mappers rest on the premise, supported by work on model stitching
and representational
convergence~\citep{bansal2021stitching,huh2024platonic,chen2025stitching},
that linear maps can connect independently trained models.

\section{Limitations and Conclusion}
\label{sec:conclusion}

\para{Limitations.} Our evaluation covers only one pair of GDN-based hybrid
models, Qwen3.5-4B and Qwen3.5-9B. Generalization to other model pairs and
recurrent architectures remains to be evaluated.
We also have not conducted systematic experiments under concurrent serving
workloads. Further evaluation is needed to assess how resource contention,
request scheduling, and cache management affect latency and throughput
when multiple requests share the system.

\para{Conclusion.} \sys enables prefix reuse across hybrid language models
even when no recurrent checkpoint is stored at the matched boundary.
Its two replay paths reconstruct the missing state on either the source or
the target model, enabling reuse without full target prefill.
Across seven long-context tasks on Qwen3.5 4B$\leftrightarrow$9B,
median utility relative to full target prefill ranges from 94.5\% to 99.8\%
across paths and transfer directions, while cache-ready measurements on
synthetic 64K-token prefixes show speedups of 68--98$\times$ with source
caches available.
Replaying on the smaller model is faster in the tested settings, but the
higher-utility path depends on the switching direction and task.
These differences motivate jointly choosing what to transfer and where to
reconstruct the missing state to balance efficiency and task utility.

\section*{Impact Statement}
This paper presents work whose goal is to reduce the computation that
multi-model language-model systems spend on reprocessing shared context. Lower
serving cost and energy use are the intended consequences. Transferring cache
state between models also moves information derived from a prompt across model
boundaries, so a deployment should apply the same isolation and access rules
to transferred caches as to the prompts they were computed from. Because a
transferred cache is an approximation, it can change model outputs relative to
a full prefill; our evaluation quantifies this effect on the tasks we tested,
and applications with strict accuracy requirements should verify it on their
own workloads. We do not see further societal consequences that need to be
highlighted here.

\bibliography{references}
\bibliographystyle{icml2026}

\newpage
\appendix
\onecolumn
\section{Complete Quality Results}
\label{app:quality}

\begin{figure}[h]
  \centering
  \includegraphics[width=0.82\textwidth]{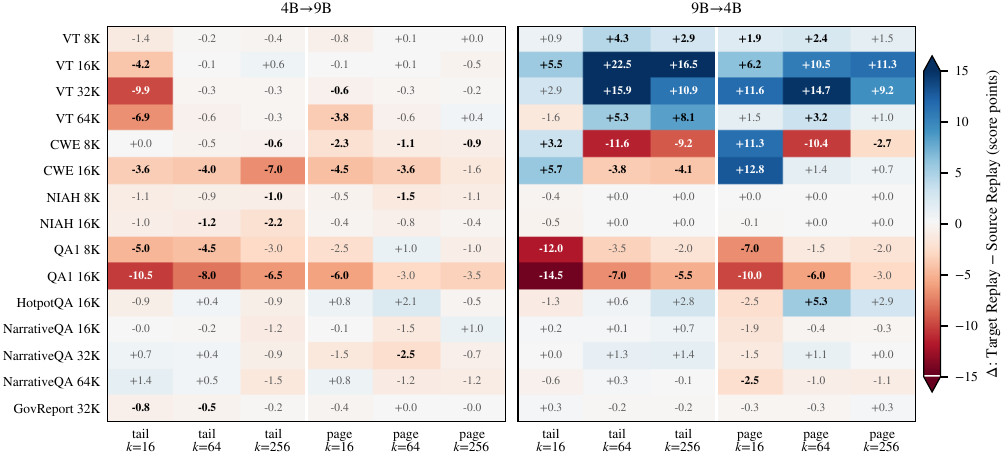}
  \caption{Paired difference \scoreDelta in score points for all 180
    conditions. Blue cells favor \targetReplay and red cells favor
    \sourceReplay. Bold values have a 95\% interval that excludes zero.}
  \label{fig:heatmap}
\end{figure}

\Cref{tab:full-quality} lists all 180 paired conditions of
\cref{sec:eval:utility}. Scores are mean task scores on a 0--100 scale. For
NarrativeQA the 200 records contain 182 unique inputs; the paired difference
weights unique inputs equally and can therefore differ slightly from the
difference of the two mean scores. \Cref{fig:heatmap} gives an overview of the
paired differences.

{\small
\setlength{\tabcolsep}{3pt}
\begin{longtable}{lllrr rrr rr rcc}
  \caption{All 180 paired conditions. \emph{Full}, \sourceReplay and \targetReplay are mean
    task scores (0--100); utility is the score as a percentage of Full;
    \scoreDelta is the paired difference in score points (\targetReplay
    minus \sourceReplay) with its 95\% clustered bootstrap interval (10{,}000 resamples, uncorrected). The last
    column names the path with the higher score when the interval excludes
    zero.}
  \label{tab:full-quality} \\
  \toprule
  & & & & & \multicolumn{3}{c}{Score} & \multicolumn{2}{c}{Utility (\% Full)} & & & \\
  \cmidrule(lr){6-8}\cmidrule(lr){9-10}
  Direction & Task & $L$ & Geom. & $k$ & Full & \sourceReplayHead & \targetReplayHead & \sourceReplayHead & \targetReplayHead & \scoreDelta & 95\% interval & Higher \\
  \midrule
  \endfirsthead
  \multicolumn{13}{l}{\emph{\Cref{tab:full-quality}, continued}} \\
  \toprule
  & & & & & \multicolumn{3}{c}{Score} & \multicolumn{2}{c}{Utility (\% Full)} & & & \\
  \cmidrule(lr){6-8}\cmidrule(lr){9-10}
  Direction & Task & $L$ & Geom. & $k$ & Full & \sourceReplayHead & \targetReplayHead & \sourceReplayHead & \targetReplayHead & \scoreDelta & 95\% interval & Higher \\
  \midrule
  \endhead
  \bottomrule
  \endfoot
  4B$\rightarrow$9B & VT & 8K & tail & 16 & 100.00 & 99.40 & 98.00 & 99.40 & 98.00 & $-1.40$ & [$-3.40$, $+0.10$] & -- \\
4B$\rightarrow$9B & VT & 8K & tail & 64 & 100.00 & 99.70 & 99.50 & 99.70 & 99.50 & $-0.20$ & [$-0.90$, $+0.30$] & -- \\
4B$\rightarrow$9B & VT & 8K & tail & 256 & 100.00 & 99.70 & 99.30 & 99.70 & 99.30 & $-0.40$ & [$-1.20$, $+0.20$] & -- \\
4B$\rightarrow$9B & VT & 8K & page & 16 & 100.00 & 99.50 & 98.70 & 99.50 & 98.70 & $-0.80$ & [$-2.20$, $+0.30$] & -- \\
4B$\rightarrow$9B & VT & 8K & page & 64 & 100.00 & 99.30 & 99.40 & 99.30 & 99.40 & $+0.10$ & [$-0.20$, $+0.40$] & -- \\
4B$\rightarrow$9B & VT & 8K & page & 256 & 100.00 & 99.60 & 99.60 & 99.60 & 99.60 & $+0.00$ & [$-0.40$, $+0.50$] & -- \\
\addlinespace[2pt]
4B$\rightarrow$9B & VT & 16K & tail & 16 & 100.00 & 99.80 & 95.60 & 99.80 & 95.60 & $-4.20$ & [$-7.10$, $-1.70$] & \sourceReplay \\
4B$\rightarrow$9B & VT & 16K & tail & 64 & 100.00 & 99.80 & 99.70 & 99.80 & 99.70 & $-0.10$ & [$-0.30$, $+0.00$] & -- \\
4B$\rightarrow$9B & VT & 16K & tail & 256 & 100.00 & 99.30 & 99.90 & 99.30 & 99.90 & $+0.60$ & [$+0.00$, $+1.70$] & -- \\
4B$\rightarrow$9B & VT & 16K & page & 16 & 100.00 & 99.80 & 99.70 & 99.80 & 99.70 & $-0.10$ & [$-0.50$, $+0.30$] & -- \\
4B$\rightarrow$9B & VT & 16K & page & 64 & 100.00 & 99.80 & 99.90 & 99.80 & 99.90 & $+0.10$ & [$+0.00$, $+0.30$] & -- \\
4B$\rightarrow$9B & VT & 16K & page & 256 & 100.00 & 99.80 & 99.30 & 99.80 & 99.30 & $-0.50$ & [$-1.70$, $+0.20$] & -- \\
\addlinespace[2pt]
4B$\rightarrow$9B & VT & 32K & tail & 16 & 99.90 & 99.90 & 90.00 & 100.00 & 90.09 & $-9.90$ & [$-14.10$, $-6.10$] & \sourceReplay \\
4B$\rightarrow$9B & VT & 32K & tail & 64 & 99.90 & 99.90 & 99.60 & 100.00 & 99.70 & $-0.30$ & [$-0.70$, $+0.00$] & -- \\
4B$\rightarrow$9B & VT & 32K & tail & 256 & 99.90 & 99.90 & 99.60 & 100.00 & 99.70 & $-0.30$ & [$-0.70$, $+0.00$] & -- \\
4B$\rightarrow$9B & VT & 32K & page & 16 & 99.90 & 99.90 & 99.30 & 100.00 & 99.40 & $-0.60$ & [$-1.10$, $-0.20$] & \sourceReplay \\
4B$\rightarrow$9B & VT & 32K & page & 64 & 99.90 & 99.90 & 99.60 & 100.00 & 99.70 & $-0.30$ & [$-0.70$, $+0.00$] & -- \\
4B$\rightarrow$9B & VT & 32K & page & 256 & 99.90 & 99.90 & 99.70 & 100.00 & 99.80 & $-0.20$ & [$-0.50$, $+0.00$] & -- \\
\addlinespace[2pt]
4B$\rightarrow$9B & VT & 64K & tail & 16 & 100.00 & 99.90 & 93.00 & 99.90 & 93.00 & $-6.90$ & [$-10.40$, $-3.70$] & \sourceReplay \\
4B$\rightarrow$9B & VT & 64K & tail & 64 & 100.00 & 99.90 & 99.30 & 99.90 & 99.30 & $-0.60$ & [$-1.70$, $+0.10$] & -- \\
4B$\rightarrow$9B & VT & 64K & tail & 256 & 100.00 & 99.90 & 99.60 & 99.90 & 99.60 & $-0.30$ & [$-0.80$, $+0.00$] & -- \\
4B$\rightarrow$9B & VT & 64K & page & 16 & 100.00 & 99.90 & 96.10 & 99.90 & 96.10 & $-3.80$ & [$-6.50$, $-1.50$] & \sourceReplay \\
4B$\rightarrow$9B & VT & 64K & page & 64 & 100.00 & 99.90 & 99.30 & 99.90 & 99.30 & $-0.60$ & [$-1.60$, $+0.00$] & -- \\
4B$\rightarrow$9B & VT & 64K & page & 256 & 100.00 & 99.40 & 99.80 & 99.40 & 99.80 & $+0.40$ & [$-0.30$, $+1.50$] & -- \\
\addlinespace[2pt]
4B$\rightarrow$9B & CWE & 8K & tail & 16 & 99.90 & 99.85 & 99.90 & 99.95 & 100.00 & $+0.05$ & [$-0.15$, $+0.25$] & -- \\
4B$\rightarrow$9B & CWE & 8K & tail & 64 & 99.90 & 99.85 & 99.30 & 99.95 & 99.40 & $-0.55$ & [$-1.55$, $+0.05$] & -- \\
4B$\rightarrow$9B & CWE & 8K & tail & 256 & 99.90 & 99.85 & 99.20 & 99.95 & 99.30 & $-0.65$ & [$-1.20$, $-0.20$] & \sourceReplay \\
4B$\rightarrow$9B & CWE & 8K & page & 16 & 99.90 & 99.95 & 97.65 & 100.05 & 97.75 & $-2.30$ & [$-4.40$, $-0.65$] & \sourceReplay \\
4B$\rightarrow$9B & CWE & 8K & page & 64 & 99.90 & 99.90 & 98.75 & 100.00 & 98.85 & $-1.15$ & [$-2.75$, $-0.05$] & \sourceReplay \\
4B$\rightarrow$9B & CWE & 8K & page & 256 & 99.90 & 99.85 & 98.90 & 99.95 & 99.00 & $-0.95$ & [$-1.75$, $-0.30$] & \sourceReplay \\
\addlinespace[2pt]
4B$\rightarrow$9B & CWE & 16K & tail & 16 & 99.95 & 99.85 & 96.20 & 99.90 & 96.25 & $-3.65$ & [$-6.25$, $-1.25$] & \sourceReplay \\
4B$\rightarrow$9B & CWE & 16K & tail & 64 & 99.95 & 99.85 & 95.80 & 99.90 & 95.85 & $-4.05$ & [$-7.00$, $-1.55$] & \sourceReplay \\
4B$\rightarrow$9B & CWE & 16K & tail & 256 & 99.95 & 99.85 & 92.90 & 99.90 & 92.95 & $-6.95$ & [$-10.45$, $-3.90$] & \sourceReplay \\
4B$\rightarrow$9B & CWE & 16K & page & 16 & 99.95 & 99.90 & 95.35 & 99.95 & 95.40 & $-4.55$ & [$-7.40$, $-2.10$] & \sourceReplay \\
4B$\rightarrow$9B & CWE & 16K & page & 64 & 99.95 & 99.60 & 95.95 & 99.65 & 96.00 & $-3.65$ & [$-6.55$, $-1.30$] & \sourceReplay \\
4B$\rightarrow$9B & CWE & 16K & page & 256 & 99.95 & 99.35 & 97.75 & 99.40 & 97.80 & $-1.60$ & [$-3.60$, $+0.00$] & -- \\
\addlinespace[2pt]
4B$\rightarrow$9B & NIAH & 8K & tail & 16 & 100.00 & 100.00 & 98.88 & 100.00 & 98.88 & $-1.12$ & [$-2.62$, $+0.00$] & -- \\
4B$\rightarrow$9B & NIAH & 8K & tail & 64 & 100.00 & 100.00 & 99.12 & 100.00 & 99.12 & $-0.88$ & [$-2.12$, $+0.00$] & -- \\
4B$\rightarrow$9B & NIAH & 8K & tail & 256 & 100.00 & 100.00 & 99.00 & 100.00 & 99.00 & $-1.00$ & [$-2.25$, $-0.12$] & \sourceReplay \\
4B$\rightarrow$9B & NIAH & 8K & page & 16 & 100.00 & 100.00 & 99.50 & 100.00 & 99.50 & $-0.50$ & [$-1.38$, $+0.00$] & -- \\
4B$\rightarrow$9B & NIAH & 8K & page & 64 & 100.00 & 100.00 & 98.50 & 100.00 & 98.50 & $-1.50$ & [$-3.00$, $-0.38$] & \sourceReplay \\
4B$\rightarrow$9B & NIAH & 8K & page & 256 & 100.00 & 100.00 & 98.88 & 100.00 & 98.88 & $-1.12$ & [$-2.62$, $+0.00$] & -- \\
\addlinespace[2pt]
4B$\rightarrow$9B & NIAH & 16K & tail & 16 & 100.00 & 99.75 & 98.75 & 99.75 & 98.75 & $-1.00$ & [$-2.50$, $+0.12$] & -- \\
4B$\rightarrow$9B & NIAH & 16K & tail & 64 & 100.00 & 100.00 & 98.75 & 100.00 & 98.75 & $-1.25$ & [$-2.75$, $-0.12$] & \sourceReplay \\
4B$\rightarrow$9B & NIAH & 16K & tail & 256 & 100.00 & 100.00 & 97.75 & 100.00 & 97.75 & $-2.25$ & [$-4.00$, $-0.75$] & \sourceReplay \\
4B$\rightarrow$9B & NIAH & 16K & page & 16 & 100.00 & 100.00 & 99.62 & 100.00 & 99.62 & $-0.38$ & [$-0.88$, $+0.00$] & -- \\
4B$\rightarrow$9B & NIAH & 16K & page & 64 & 100.00 & 100.00 & 99.25 & 100.00 & 99.25 & $-0.75$ & [$-1.88$, $+0.00$] & -- \\
4B$\rightarrow$9B & NIAH & 16K & page & 256 & 100.00 & 100.00 & 99.62 & 100.00 & 99.62 & $-0.38$ & [$-1.12$, $+0.00$] & -- \\
\addlinespace[2pt]
4B$\rightarrow$9B & QA1 & 8K & tail & 16 & 87.00 & 82.50 & 77.50 & 94.83 & 89.08 & $-5.00$ & [$-9.50$, $-0.50$] & \sourceReplay \\
4B$\rightarrow$9B & QA1 & 8K & tail & 64 & 87.00 & 82.00 & 77.50 & 94.25 & 89.08 & $-4.50$ & [$-8.00$, $-1.50$] & \sourceReplay \\
4B$\rightarrow$9B & QA1 & 8K & tail & 256 & 87.00 & 82.50 & 79.50 & 94.83 & 91.38 & $-3.00$ & [$-6.00$, $+0.00$] & -- \\
4B$\rightarrow$9B & QA1 & 8K & page & 16 & 87.00 & 81.00 & 78.50 & 93.10 & 90.23 & $-2.50$ & [$-6.50$, $+1.50$] & -- \\
4B$\rightarrow$9B & QA1 & 8K & page & 64 & 87.00 & 81.50 & 82.50 & 93.68 & 94.83 & $+1.00$ & [$-2.00$, $+4.00$] & -- \\
4B$\rightarrow$9B & QA1 & 8K & page & 256 & 87.00 & 83.00 & 82.00 & 95.40 & 94.25 & $-1.00$ & [$-4.00$, $+2.00$] & -- \\
\addlinespace[2pt]
4B$\rightarrow$9B & QA1 & 16K & tail & 16 & 85.50 & 82.00 & 71.50 & 95.91 & 83.63 & $-10.50$ & [$-15.50$, $-5.50$] & \sourceReplay \\
4B$\rightarrow$9B & QA1 & 16K & tail & 64 & 85.50 & 81.50 & 73.50 & 95.32 & 85.96 & $-8.00$ & [$-12.00$, $-4.00$] & \sourceReplay \\
4B$\rightarrow$9B & QA1 & 16K & tail & 256 & 85.50 & 82.00 & 75.50 & 95.91 & 88.30 & $-6.50$ & [$-10.50$, $-3.00$] & \sourceReplay \\
4B$\rightarrow$9B & QA1 & 16K & page & 16 & 85.50 & 81.00 & 75.00 & 94.74 & 87.72 & $-6.00$ & [$-10.00$, $-2.00$] & \sourceReplay \\
4B$\rightarrow$9B & QA1 & 16K & page & 64 & 85.50 & 80.50 & 77.50 & 94.15 & 90.64 & $-3.00$ & [$-6.50$, $+0.00$] & -- \\
4B$\rightarrow$9B & QA1 & 16K & page & 256 & 85.50 & 81.50 & 78.00 & 95.32 & 91.23 & $-3.50$ & [$-7.00$, $+0.00$] & -- \\
\addlinespace[2pt]
4B$\rightarrow$9B & HotpotQA & 16K & tail & 16 & 61.60 & 62.97 & 62.08 & 102.23 & 100.79 & $-0.89$ & [$-5.18$, $+3.35$] & -- \\
4B$\rightarrow$9B & HotpotQA & 16K & tail & 64 & 61.60 & 62.79 & 63.24 & 101.93 & 102.65 & $+0.45$ & [$-3.41$, $+4.23$] & -- \\
4B$\rightarrow$9B & HotpotQA & 16K & tail & 256 & 61.60 & 63.73 & 62.82 & 103.46 & 101.97 & $-0.91$ & [$-4.44$, $+2.55$] & -- \\
4B$\rightarrow$9B & HotpotQA & 16K & page & 16 & 61.60 & 62.40 & 63.19 & 101.30 & 102.58 & $+0.79$ & [$-3.49$, $+5.03$] & -- \\
4B$\rightarrow$9B & HotpotQA & 16K & page & 64 & 61.60 & 63.18 & 65.32 & 102.56 & 106.04 & $+2.15$ & [$-1.52$, $+6.00$] & -- \\
4B$\rightarrow$9B & HotpotQA & 16K & page & 256 & 61.60 & 64.91 & 64.45 & 105.38 & 104.63 & $-0.46$ & [$-3.62$, $+2.66$] & -- \\
\addlinespace[2pt]
4B$\rightarrow$9B & NarrativeQA & 16K & tail & 16 & 24.50 & 23.92 & 23.90 & 97.61 & 97.54 & $-0.02$ & [$-2.46$, $+2.28$] & -- \\
4B$\rightarrow$9B & NarrativeQA & 16K & tail & 64 & 24.50 & 24.10 & 23.93 & 98.36 & 97.66 & $-0.17$ & [$-2.43$, $+2.14$] & -- \\
4B$\rightarrow$9B & NarrativeQA & 16K & tail & 256 & 24.50 & 24.25 & 23.06 & 98.98 & 94.10 & $-1.19$ & [$-3.23$, $+0.83$] & -- \\
4B$\rightarrow$9B & NarrativeQA & 16K & page & 16 & 24.50 & 24.38 & 24.32 & 99.48 & 99.25 & $-0.06$ & [$-2.25$, $+2.11$] & -- \\
4B$\rightarrow$9B & NarrativeQA & 16K & page & 64 & 24.50 & 25.21 & 23.70 & 102.87 & 96.70 & $-1.51$ & [$-3.93$, $+0.84$] & -- \\
4B$\rightarrow$9B & NarrativeQA & 16K & page & 256 & 24.50 & 24.23 & 25.22 & 98.86 & 102.92 & $+0.99$ & [$-1.01$, $+2.93$] & -- \\
\addlinespace[2pt]
4B$\rightarrow$9B & NarrativeQA & 32K & tail & 16 & 27.69 & 26.68 & 27.38 & 96.35 & 98.87 & $+0.70$ & [$-2.10$, $+3.53$] & -- \\
4B$\rightarrow$9B & NarrativeQA & 32K & tail & 64 & 27.69 & 25.85 & 26.24 & 93.36 & 94.76 & $+0.39$ & [$-1.28$, $+2.13$] & -- \\
4B$\rightarrow$9B & NarrativeQA & 32K & tail & 256 & 27.69 & 26.58 & 25.67 & 95.97 & 92.68 & $-0.91$ & [$-3.33$, $+1.42$] & -- \\
4B$\rightarrow$9B & NarrativeQA & 32K & page & 16 & 27.69 & 27.61 & 26.07 & 99.70 & 94.15 & $-1.54$ & [$-3.95$, $+0.66$] & -- \\
4B$\rightarrow$9B & NarrativeQA & 32K & page & 64 & 27.69 & 28.60 & 26.08 & 103.26 & 94.19 & $-2.51$ & [$-5.22$, $-0.01$] & \sourceReplay \\
4B$\rightarrow$9B & NarrativeQA & 32K & page & 256 & 27.69 & 26.99 & 26.28 & 97.48 & 94.90 & $-0.71$ & [$-2.63$, $+1.18$] & -- \\
\addlinespace[2pt]
4B$\rightarrow$9B & NarrativeQA & 64K & tail & 16 & 28.96 & 28.46 & 29.82 & 98.28 & 103.00 & $+1.37$ & [$-1.47$, $+4.19$] & -- \\
4B$\rightarrow$9B & NarrativeQA & 64K & tail & 64 & 28.96 & 28.13 & 28.59 & 97.15 & 98.74 & $+0.46$ & [$-1.10$, $+2.21$] & -- \\
4B$\rightarrow$9B & NarrativeQA & 64K & tail & 256 & 28.96 & 28.79 & 27.25 & 99.44 & 94.11 & $-1.54$ & [$-3.56$, $+0.32$] & -- \\
4B$\rightarrow$9B & NarrativeQA & 64K & page & 16 & 28.96 & 29.14 & 29.94 & 100.64 & 103.39 & $+0.80$ & [$-1.49$, $+3.10$] & -- \\
4B$\rightarrow$9B & NarrativeQA & 64K & page & 64 & 28.96 & 30.03 & 28.83 & 103.71 & 99.57 & $-1.20$ & [$-3.73$, $+1.26$] & -- \\
4B$\rightarrow$9B & NarrativeQA & 64K & page & 256 & 28.96 & 28.80 & 27.64 & 99.46 & 95.45 & $-1.16$ & [$-3.05$, $+0.75$] & -- \\
\addlinespace[2pt]
4B$\rightarrow$9B & GovReport & 32K & tail & 16 & 21.45 & 20.19 & 19.39 & 94.10 & 90.39 & $-0.80$ & [$-1.18$, $-0.41$] & \sourceReplay \\
4B$\rightarrow$9B & GovReport & 32K & tail & 64 & 21.45 & 20.46 & 19.98 & 95.36 & 93.13 & $-0.48$ & [$-0.91$, $-0.05$] & \sourceReplay \\
4B$\rightarrow$9B & GovReport & 32K & tail & 256 & 21.45 & 20.57 & 20.39 & 95.89 & 95.08 & $-0.17$ & [$-0.59$, $+0.26$] & -- \\
4B$\rightarrow$9B & GovReport & 32K & page & 16 & 21.45 & 20.09 & 19.71 & 93.67 & 91.90 & $-0.38$ & [$-0.80$, $+0.04$] & -- \\
4B$\rightarrow$9B & GovReport & 32K & page & 64 & 21.45 & 20.09 & 20.11 & 93.66 & 93.75 & $+0.02$ & [$-0.41$, $+0.44$] & -- \\
4B$\rightarrow$9B & GovReport & 32K & page & 256 & 21.45 & 20.39 & 20.35 & 95.04 & 94.88 & $-0.03$ & [$-0.44$, $+0.37$] & -- \\
\addlinespace[2pt]
9B$\rightarrow$4B & VT & 8K & tail & 16 & 100.00 & 99.10 & 100.00 & 99.10 & 100.00 & $+0.90$ & [$+0.00$, $+2.30$] & -- \\
9B$\rightarrow$4B & VT & 8K & tail & 64 & 100.00 & 95.50 & 99.80 & 95.50 & 99.80 & $+4.30$ & [$+1.60$, $+7.40$] & \targetReplay \\
9B$\rightarrow$4B & VT & 8K & tail & 256 & 100.00 & 97.10 & 100.00 & 97.10 & 100.00 & $+2.90$ & [$+0.90$, $+5.40$] & \targetReplay \\
9B$\rightarrow$4B & VT & 8K & page & 16 & 100.00 & 98.00 & 99.90 & 98.00 & 99.90 & $+1.90$ & [$+0.30$, $+4.00$] & \targetReplay \\
9B$\rightarrow$4B & VT & 8K & page & 64 & 100.00 & 97.50 & 99.90 & 97.50 & 99.90 & $+2.40$ & [$+0.40$, $+4.80$] & \targetReplay \\
9B$\rightarrow$4B & VT & 8K & page & 256 & 100.00 & 98.50 & 100.00 & 98.50 & 100.00 & $+1.50$ & [$+0.00$, $+3.50$] & -- \\
\addlinespace[2pt]
9B$\rightarrow$4B & VT & 16K & tail & 16 & 99.30 & 93.50 & 99.00 & 94.16 & 99.70 & $+5.50$ & [$+2.00$, $+9.00$] & \targetReplay \\
9B$\rightarrow$4B & VT & 16K & tail & 64 & 99.30 & 77.50 & 100.00 & 78.05 & 100.70 & $+22.50$ & [$+17.00$, $+28.50$] & \targetReplay \\
9B$\rightarrow$4B & VT & 16K & tail & 256 & 99.30 & 83.50 & 100.00 & 84.09 & 100.70 & $+16.50$ & [$+11.50$, $+22.00$] & \targetReplay \\
9B$\rightarrow$4B & VT & 16K & page & 16 & 99.30 & 93.50 & 99.70 & 94.16 & 100.40 & $+6.20$ & [$+3.00$, $+9.70$] & \targetReplay \\
9B$\rightarrow$4B & VT & 16K & page & 64 & 99.30 & 89.50 & 100.00 & 90.13 & 100.70 & $+10.50$ & [$+6.50$, $+15.00$] & \targetReplay \\
9B$\rightarrow$4B & VT & 16K & page & 256 & 99.30 & 88.70 & 100.00 & 89.33 & 100.70 & $+11.30$ & [$+7.30$, $+15.70$] & \targetReplay \\
\addlinespace[2pt]
9B$\rightarrow$4B & VT & 32K & tail & 16 & 96.30 & 94.50 & 97.40 & 98.13 & 101.14 & $+2.90$ & [$-0.70$, $+6.80$] & -- \\
9B$\rightarrow$4B & VT & 32K & tail & 64 & 96.30 & 84.00 & 99.90 & 87.23 & 103.74 & $+15.90$ & [$+11.00$, $+21.20$] & \targetReplay \\
9B$\rightarrow$4B & VT & 32K & tail & 256 & 96.30 & 89.00 & 99.90 & 92.42 & 103.74 & $+10.90$ & [$+6.90$, $+15.40$] & \targetReplay \\
9B$\rightarrow$4B & VT & 32K & page & 16 & 96.30 & 87.00 & 98.60 & 90.34 & 102.39 & $+11.60$ & [$+7.10$, $+16.40$] & \targetReplay \\
9B$\rightarrow$4B & VT & 32K & page & 64 & 96.30 & 85.20 & 99.90 & 88.47 & 103.74 & $+14.70$ & [$+10.00$, $+19.80$] & \targetReplay \\
9B$\rightarrow$4B & VT & 32K & page & 256 & 96.30 & 90.70 & 99.90 & 94.18 & 103.74 & $+9.20$ & [$+5.40$, $+13.40$] & \targetReplay \\
\addlinespace[2pt]
9B$\rightarrow$4B & VT & 64K & tail & 16 & 82.90 & 94.50 & 92.90 & 113.99 & 112.06 & $-1.60$ & [$-6.00$, $+2.70$] & -- \\
9B$\rightarrow$4B & VT & 64K & tail & 64 & 82.90 & 92.70 & 98.00 & 111.82 & 118.21 & $+5.30$ & [$+1.90$, $+9.00$] & \targetReplay \\
9B$\rightarrow$4B & VT & 64K & tail & 256 & 82.90 & 91.20 & 99.30 & 110.01 & 119.78 & $+8.10$ & [$+4.50$, $+12.00$] & \targetReplay \\
9B$\rightarrow$4B & VT & 64K & page & 16 & 82.90 & 93.30 & 94.80 & 112.55 & 114.35 & $+1.50$ & [$-2.40$, $+5.50$] & -- \\
9B$\rightarrow$4B & VT & 64K & page & 64 & 82.90 & 95.30 & 98.50 & 114.96 & 118.82 & $+3.20$ & [$+0.70$, $+6.10$] & \targetReplay \\
9B$\rightarrow$4B & VT & 64K & page & 256 & 82.90 & 96.30 & 97.30 & 116.16 & 117.37 & $+1.00$ & [$-1.50$, $+3.70$] & -- \\
\addlinespace[2pt]
9B$\rightarrow$4B & CWE & 8K & tail & 16 & 99.85 & 93.75 & 97.00 & 93.89 & 97.15 & $+3.25$ & [$+0.30$, $+6.50$] & \targetReplay \\
9B$\rightarrow$4B & CWE & 8K & tail & 64 & 99.85 & 96.80 & 85.25 & 96.95 & 85.38 & $-11.55$ & [$-14.55$, $-8.45$] & \sourceReplay \\
9B$\rightarrow$4B & CWE & 8K & tail & 256 & 99.85 & 98.50 & 89.25 & 98.65 & 89.38 & $-9.25$ & [$-11.45$, $-7.05$] & \sourceReplay \\
9B$\rightarrow$4B & CWE & 8K & page & 16 & 99.85 & 79.80 & 91.15 & 79.92 & 91.29 & $+11.35$ & [$+6.00$, $+17.10$] & \targetReplay \\
9B$\rightarrow$4B & CWE & 8K & page & 64 & 99.85 & 93.20 & 82.75 & 93.34 & 82.87 & $-10.45$ & [$-14.30$, $-6.35$] & \sourceReplay \\
9B$\rightarrow$4B & CWE & 8K & page & 256 & 99.85 & 96.75 & 94.05 & 96.90 & 94.19 & $-2.70$ & [$-4.65$, $-0.65$] & \sourceReplay \\
\addlinespace[2pt]
9B$\rightarrow$4B & CWE & 16K & tail & 16 & 99.30 & 87.65 & 93.30 & 88.27 & 93.96 & $+5.65$ & [$+1.70$, $+9.90$] & \targetReplay \\
9B$\rightarrow$4B & CWE & 16K & tail & 64 & 99.30 & 96.45 & 92.65 & 97.13 & 93.30 & $-3.80$ & [$-6.30$, $-1.30$] & \sourceReplay \\
9B$\rightarrow$4B & CWE & 16K & tail & 256 & 99.30 & 97.70 & 93.55 & 98.39 & 94.21 & $-4.15$ & [$-6.25$, $-2.20$] & \sourceReplay \\
9B$\rightarrow$4B & CWE & 16K & page & 16 & 99.30 & 77.50 & 90.25 & 78.05 & 90.89 & $+12.75$ & [$+6.90$, $+18.95$] & \targetReplay \\
9B$\rightarrow$4B & CWE & 16K & page & 64 & 99.30 & 91.50 & 92.90 & 92.15 & 93.55 & $+1.40$ & [$-2.10$, $+5.25$] & -- \\
9B$\rightarrow$4B & CWE & 16K & page & 256 & 99.30 & 96.40 & 97.10 & 97.08 & 97.78 & $+0.70$ & [$-1.25$, $+3.00$] & -- \\
\addlinespace[2pt]
9B$\rightarrow$4B & NIAH & 8K & tail & 16 & 100.00 & 100.00 & 99.62 & 100.00 & 99.62 & $-0.38$ & [$-1.12$, $+0.00$] & -- \\
9B$\rightarrow$4B & NIAH & 8K & tail & 64 & 100.00 & 100.00 & 100.00 & 100.00 & 100.00 & $+0.00$ & [$+0.00$, $+0.00$] & -- \\
9B$\rightarrow$4B & NIAH & 8K & tail & 256 & 100.00 & 100.00 & 100.00 & 100.00 & 100.00 & $+0.00$ & [$+0.00$, $+0.00$] & -- \\
9B$\rightarrow$4B & NIAH & 8K & page & 16 & 100.00 & 100.00 & 100.00 & 100.00 & 100.00 & $+0.00$ & [$+0.00$, $+0.00$] & -- \\
9B$\rightarrow$4B & NIAH & 8K & page & 64 & 100.00 & 100.00 & 100.00 & 100.00 & 100.00 & $+0.00$ & [$+0.00$, $+0.00$] & -- \\
9B$\rightarrow$4B & NIAH & 8K & page & 256 & 100.00 & 100.00 & 100.00 & 100.00 & 100.00 & $+0.00$ & [$+0.00$, $+0.00$] & -- \\
\addlinespace[2pt]
9B$\rightarrow$4B & NIAH & 16K & tail & 16 & 100.00 & 100.00 & 99.50 & 100.00 & 99.50 & $-0.50$ & [$-1.38$, $+0.00$] & -- \\
9B$\rightarrow$4B & NIAH & 16K & tail & 64 & 100.00 & 100.00 & 100.00 & 100.00 & 100.00 & $+0.00$ & [$+0.00$, $+0.00$] & -- \\
9B$\rightarrow$4B & NIAH & 16K & tail & 256 & 100.00 & 100.00 & 100.00 & 100.00 & 100.00 & $+0.00$ & [$+0.00$, $+0.00$] & -- \\
9B$\rightarrow$4B & NIAH & 16K & page & 16 & 100.00 & 100.00 & 99.88 & 100.00 & 99.88 & $-0.12$ & [$-0.38$, $+0.00$] & -- \\
9B$\rightarrow$4B & NIAH & 16K & page & 64 & 100.00 & 100.00 & 100.00 & 100.00 & 100.00 & $+0.00$ & [$+0.00$, $+0.00$] & -- \\
9B$\rightarrow$4B & NIAH & 16K & page & 256 & 100.00 & 100.00 & 100.00 & 100.00 & 100.00 & $+0.00$ & [$+0.00$, $+0.00$] & -- \\
\addlinespace[2pt]
9B$\rightarrow$4B & QA1 & 8K & tail & 16 & 85.00 & 83.00 & 71.00 & 97.65 & 83.53 & $-12.00$ & [$-16.50$, $-7.50$] & \sourceReplay \\
9B$\rightarrow$4B & QA1 & 8K & tail & 64 & 85.00 & 82.50 & 79.00 & 97.06 & 92.94 & $-3.50$ & [$-7.00$, $+0.00$] & -- \\
9B$\rightarrow$4B & QA1 & 8K & tail & 256 & 85.00 & 82.50 & 80.50 & 97.06 & 94.71 & $-2.00$ & [$-5.00$, $+0.50$] & -- \\
9B$\rightarrow$4B & QA1 & 8K & page & 16 & 85.00 & 83.50 & 76.50 & 98.24 & 90.00 & $-7.00$ & [$-11.00$, $-3.50$] & \sourceReplay \\
9B$\rightarrow$4B & QA1 & 8K & page & 64 & 85.00 & 82.50 & 81.00 & 97.06 & 95.29 & $-1.50$ & [$-5.00$, $+1.50$] & -- \\
9B$\rightarrow$4B & QA1 & 8K & page & 256 & 85.00 & 82.50 & 80.50 & 97.06 & 94.71 & $-2.00$ & [$-5.50$, $+1.50$] & -- \\
\addlinespace[2pt]
9B$\rightarrow$4B & QA1 & 16K & tail & 16 & 84.50 & 81.00 & 66.50 & 95.86 & 78.70 & $-14.50$ & [$-20.00$, $-9.00$] & \sourceReplay \\
9B$\rightarrow$4B & QA1 & 16K & tail & 64 & 84.50 & 83.00 & 76.00 & 98.22 & 89.94 & $-7.00$ & [$-12.00$, $-2.50$] & \sourceReplay \\
9B$\rightarrow$4B & QA1 & 16K & tail & 256 & 84.50 & 84.00 & 78.50 & 99.41 & 92.90 & $-5.50$ & [$-9.50$, $-2.00$] & \sourceReplay \\
9B$\rightarrow$4B & QA1 & 16K & page & 16 & 84.50 & 81.50 & 71.50 & 96.45 & 84.62 & $-10.00$ & [$-15.50$, $-5.00$] & \sourceReplay \\
9B$\rightarrow$4B & QA1 & 16K & page & 64 & 84.50 & 83.00 & 77.00 & 98.22 & 91.12 & $-6.00$ & [$-10.50$, $-1.50$] & \sourceReplay \\
9B$\rightarrow$4B & QA1 & 16K & page & 256 & 84.50 & 83.50 & 80.50 & 98.82 & 95.27 & $-3.00$ & [$-6.50$, $+0.50$] & -- \\
\addlinespace[2pt]
9B$\rightarrow$4B & HotpotQA & 16K & tail & 16 & 65.03 & 59.80 & 58.53 & 91.95 & 90.00 & $-1.27$ & [$-5.43$, $+2.70$] & -- \\
9B$\rightarrow$4B & HotpotQA & 16K & tail & 64 & 65.03 & 59.69 & 60.25 & 91.78 & 92.65 & $+0.56$ & [$-2.44$, $+3.63$] & -- \\
9B$\rightarrow$4B & HotpotQA & 16K & tail & 256 & 65.03 & 58.55 & 61.32 & 90.02 & 94.29 & $+2.78$ & [$-0.46$, $+6.15$] & -- \\
9B$\rightarrow$4B & HotpotQA & 16K & page & 16 & 65.03 & 59.98 & 57.51 & 92.23 & 88.43 & $-2.47$ & [$-6.55$, $+1.63$] & -- \\
9B$\rightarrow$4B & HotpotQA & 16K & page & 64 & 65.03 & 57.96 & 63.25 & 89.12 & 97.25 & $+5.29$ & [$+1.32$, $+9.40$] & \targetReplay \\
9B$\rightarrow$4B & HotpotQA & 16K & page & 256 & 65.03 & 57.85 & 60.77 & 88.96 & 93.44 & $+2.92$ & [$-0.15$, $+6.14$] & -- \\
\addlinespace[2pt]
9B$\rightarrow$4B & NarrativeQA & 16K & tail & 16 & 24.24 & 22.46 & 22.68 & 92.66 & 93.56 & $+0.22$ & [$-2.36$, $+2.72$] & -- \\
9B$\rightarrow$4B & NarrativeQA & 16K & tail & 64 & 24.24 & 22.71 & 22.84 & 93.68 & 94.21 & $+0.13$ & [$-2.03$, $+2.18$] & -- \\
9B$\rightarrow$4B & NarrativeQA & 16K & tail & 256 & 24.24 & 22.65 & 23.33 & 93.46 & 96.26 & $+0.68$ & [$-1.06$, $+2.32$] & -- \\
9B$\rightarrow$4B & NarrativeQA & 16K & page & 16 & 24.24 & 22.94 & 21.00 & 94.64 & 86.64 & $-1.94$ & [$-4.33$, $+0.14$] & -- \\
9B$\rightarrow$4B & NarrativeQA & 16K & page & 64 & 24.24 & 22.87 & 22.48 & 94.33 & 92.75 & $-0.38$ & [$-2.68$, $+1.84$] & -- \\
9B$\rightarrow$4B & NarrativeQA & 16K & page & 256 & 24.24 & 22.69 & 22.42 & 93.60 & 92.48 & $-0.27$ & [$-2.31$, $+1.65$] & -- \\
\addlinespace[2pt]
9B$\rightarrow$4B & NarrativeQA & 32K & tail & 16 & 27.60 & 25.03 & 25.04 & 90.67 & 90.72 & $+0.01$ & [$-2.33$, $+2.41$] & -- \\
9B$\rightarrow$4B & NarrativeQA & 32K & tail & 64 & 27.60 & 24.65 & 25.92 & 89.29 & 93.89 & $+1.27$ & [$-0.62$, $+3.20$] & -- \\
9B$\rightarrow$4B & NarrativeQA & 32K & tail & 256 & 27.60 & 25.04 & 26.47 & 90.71 & 95.88 & $+1.43$ & [$-0.32$, $+3.17$] & -- \\
9B$\rightarrow$4B & NarrativeQA & 32K & page & 16 & 27.60 & 25.16 & 23.69 & 91.16 & 85.80 & $-1.48$ & [$-4.05$, $+0.97$] & -- \\
9B$\rightarrow$4B & NarrativeQA & 32K & page & 64 & 27.60 & 24.68 & 25.80 & 89.39 & 93.48 & $+1.13$ & [$-1.09$, $+3.50$] & -- \\
9B$\rightarrow$4B & NarrativeQA & 32K & page & 256 & 27.60 & 25.30 & 25.34 & 91.66 & 91.81 & $+0.04$ & [$-2.19$, $+2.28$] & -- \\
\addlinespace[2pt]
9B$\rightarrow$4B & NarrativeQA & 64K & tail & 16 & 29.01 & 27.12 & 26.52 & 93.48 & 91.42 & $-0.60$ & [$-3.13$, $+1.92$] & -- \\
9B$\rightarrow$4B & NarrativeQA & 64K & tail & 64 & 29.01 & 26.82 & 27.08 & 92.46 & 93.35 & $+0.26$ & [$-1.98$, $+2.53$] & -- \\
9B$\rightarrow$4B & NarrativeQA & 64K & tail & 256 & 29.01 & 27.32 & 27.27 & 94.16 & 93.98 & $-0.05$ & [$-2.08$, $+1.91$] & -- \\
9B$\rightarrow$4B & NarrativeQA & 64K & page & 16 & 29.01 & 27.04 & 24.52 & 93.19 & 84.51 & $-2.52$ & [$-4.97$, $-0.29$] & \sourceReplay \\
9B$\rightarrow$4B & NarrativeQA & 64K & page & 64 & 29.01 & 26.99 & 25.96 & 93.04 & 89.48 & $-1.03$ & [$-3.53$, $+1.54$] & -- \\
9B$\rightarrow$4B & NarrativeQA & 64K & page & 256 & 29.01 & 27.59 & 26.45 & 95.11 & 91.17 & $-1.14$ & [$-3.20$, $+0.89$] & -- \\
\addlinespace[2pt]
9B$\rightarrow$4B & GovReport & 32K & tail & 16 & 21.69 & 19.77 & 20.10 & 91.13 & 92.64 & $+0.33$ & [$-0.05$, $+0.73$] & -- \\
9B$\rightarrow$4B & GovReport & 32K & tail & 64 & 21.69 & 20.23 & 20.06 & 93.23 & 92.49 & $-0.16$ & [$-0.57$, $+0.24$] & -- \\
9B$\rightarrow$4B & GovReport & 32K & tail & 256 & 21.69 & 20.07 & 19.92 & 92.53 & 91.82 & $-0.15$ & [$-0.54$, $+0.24$] & -- \\
9B$\rightarrow$4B & GovReport & 32K & page & 16 & 21.69 & 20.33 & 20.02 & 93.72 & 92.27 & $-0.31$ & [$-0.74$, $+0.12$] & -- \\
9B$\rightarrow$4B & GovReport & 32K & page & 64 & 21.69 & 20.33 & 20.06 & 93.73 & 92.47 & $-0.27$ & [$-0.66$, $+0.11$] & -- \\
9B$\rightarrow$4B & GovReport & 32K & page & 256 & 21.69 & 20.11 & 20.44 & 92.71 & 94.20 & $+0.32$ & [$-0.04$, $+0.68$] & -- \\
 
\end{longtable}
}

\section{Complete Efficiency Results}
\label{app:efficiency}

\begin{figure}[h]
  \centering
  \includegraphics[width=0.42\textwidth]{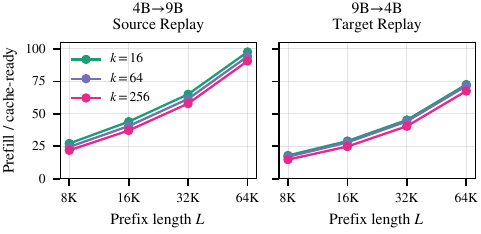}
  \caption{Target prefill time divided by cache-ready latency of the faster
    path, on synthetic prefixes.}
  \label{fig:speedup}
\end{figure}

\Cref{tab:full-efficiency} gives cache-ready latency for every direction,
prefix length and budget on synthetic and real \vt inputs, and
\cref{fig:speedup} plots the speedup over target prefill. \Cref{tab:phases-fa}
and \cref{tab:phases-gdn} give the stage times behind \cref{sec:eval:stages}.
Stage times come from in-request event timing in five diagnostic runs per
condition. They are averaged within a condition and summarized by the median
across conditions; they are not independent component benchmarks and do not
sum to the cache-ready latency.

\begin{table}[h]
  \caption{Cache-ready latency (ms; median over geometries, and over the five
    inputs for real \vt). Target prefill and the speedup of the faster path
    are available for synthetic prefixes only.}
  \label{tab:full-efficiency}
  \centering
  \small
  \begin{tabular}{llr rr rr rr}
    \toprule
    & & & \multicolumn{2}{c}{Synthetic} & Target & & \multicolumn{2}{c}{Real \vt} \\
    \cmidrule(lr){4-5}\cmidrule(lr){8-9}
    Direction & $L$ & $k$ & \sourceReplayHead & \targetReplayHead & prefill & Speedup & \sourceReplayHead & \targetReplayHead \\
    \midrule
    4B$\rightarrow$9B & 8K & 16 & 10.925 & 12.854 & 296.58 & 27.15$\times$ & 11.502 & 12.669 \\
 &  & 64 & 12.123 & 13.516 & 296.58 & 24.46$\times$ & 12.591 & 14.031 \\
 &  & 256 & 13.555 & 15.774 & 296.58 & 21.88$\times$ & 13.289 & 15.574 \\
\addlinespace[2pt]
 & 16K & 16 & 14.210 & 16.265 & 624.69 & 43.96$\times$ & 14.902 & 16.170 \\
 &  & 64 & 15.412 & 16.700 & 624.69 & 40.53$\times$ & 15.350 & 16.603 \\
 &  & 256 & 16.814 & 19.167 & 624.69 & 37.15$\times$ & 16.684 & 19.016 \\
\addlinespace[2pt]
 & 32K & 16 & 20.594 & 22.508 & 1339.83 & 65.06$\times$ & 21.256 & 22.417 \\
 &  & 64 & 21.796 & 22.963 & 1339.83 & 61.47$\times$ & 21.679 & 22.864 \\
 &  & 256 & 23.142 & 25.428 & 1339.83 & 57.90$\times$ & 23.020 & 25.315 \\
\addlinespace[2pt]
 & 64K & 16 & 33.192 & 35.240 & 3241.00 & 97.64$\times$ & 33.835 & 35.098 \\
 &  & 64 & 34.414 & 35.674 & 3241.00 & 94.18$\times$ & 34.288 & 35.560 \\
 &  & 256 & 35.769 & 38.128 & 3241.00 & 90.61$\times$ & 35.591 & 37.942 \\
\midrule
9B$\rightarrow$4B & 8K & 16 & 12.270 & 11.558 & 207.28 & 17.93$\times$ & 12.865 & 11.368 \\
 &  & 64 & 13.503 & 12.274 & 207.28 & 16.89$\times$ & 13.548 & 12.302 \\
 &  & 256 & 15.432 & 14.077 & 207.28 & 14.72$\times$ & 15.203 & 13.892 \\
\addlinespace[2pt]
 & 16K & 16 & 15.589 & 14.856 & 431.33 & 29.03$\times$ & 16.303 & 14.812 \\
 &  & 64 & 16.842 & 15.418 & 431.33 & 27.98$\times$ & 16.734 & 15.313 \\
 &  & 256 & 18.720 & 17.393 & 431.33 & 24.80$\times$ & 18.647 & 17.345 \\
\addlinespace[2pt]
 & 32K & 16 & 21.947 & 21.211 & 959.94 & 45.26$\times$ & 22.632 & 21.127 \\
 &  & 64 & 23.149 & 21.750 & 959.94 & 44.13$\times$ & 23.057 & 21.651 \\
 &  & 256 & 25.035 & 23.736 & 959.94 & 40.44$\times$ & 24.932 & 23.626 \\
\addlinespace[2pt]
 & 64K & 16 & 34.632 & 33.931 & 2461.66 & 72.55$\times$ & 35.305 & 33.834 \\
 &  & 64 & 35.883 & 34.458 & 2461.66 & 71.44$\times$ & 35.742 & 34.313 \\
 &  & 256 & 37.753 & 36.437 & 2461.66 & 67.56$\times$ & 37.627 & 36.342 \\
 
    \bottomrule
  \end{tabular}
\end{table}

\begin{table}[h]
  \caption{Stage times of the shared FA path (ms) on synthetic prefixes.}
  \label{tab:phases-fa}
  \centering
  \small
  \begin{tabular}{ll rrr}
    \toprule
    Direction & $L$ & Pack & Transfer & Map and install \\
    \midrule
    4B$\rightarrow$9B & 8K & 0.53 & 0.78 & 2.54 \\
 & 16K & 0.95 & 1.54 & 4.71 \\
 & 32K & 1.79 & 3.04 & 8.67 \\
 & 64K & 3.46 & 6.06 & 16.64 \\
\midrule
9B$\rightarrow$4B & 8K & 0.53 & 0.78 & 2.56 \\
 & 16K & 0.95 & 1.54 & 4.70 \\
 & 32K & 1.79 & 3.04 & 8.70 \\
 & 64K & 3.47 & 6.06 & 16.70 \\
 
    \bottomrule
  \end{tabular}
\end{table}

\begin{table}[h]
  \caption{Stage times of the GDN branch (ms) on synthetic prefixes.}
  \label{tab:phases-gdn}
  \centering
  \small
  \setlength{\tabcolsep}{4.5pt}
  \begin{tabular}{lr rrrrrr rrrrr}
    \toprule
    & & \multicolumn{6}{c}{\sourceReplay} & \multicolumn{5}{c}{\targetReplay} \\
    \cmidrule(lr){3-8}\cmidrule(lr){9-13}
    Direction & $k$ & Gather & \shortstack{Source\\replay} & Pack & Transfer & Map & Install
      & Pack & Transfer & Map & \shortstack{Target\\replay} & Install \\
    \midrule
    4B$\rightarrow$9B & 16 & 0.15 & 5.81 & 0.04 & 0.20 & 0.42 & 0.29 & 0.007 & 0.053 & 0.48 & 7.95 & 0.29 \\
 & 64 & 0.09 & 7.10 & 0.04 & 0.20 & 0.42 & 0.29 & 0.009 & 0.058 & 0.45 & 8.46 & 0.29 \\
 & 256 & 0.10 & 8.47 & 0.04 & 0.19 & 0.42 & 0.29 & 0.013 & 0.076 & 1.03 & 10.30 & 0.29 \\
\midrule
9B$\rightarrow$4B & 16 & 0.15 & 7.18 & 0.04 & 0.20 & 0.43 & 0.30 & 0.008 & 0.051 & 0.39 & 6.60 & 0.30 \\
 & 64 & 0.10 & 8.50 & 0.04 & 0.19 & 0.43 & 0.29 & 0.010 & 0.058 & 0.51 & 7.12 & 0.30 \\
 & 256 & 0.11 & 10.37 & 0.04 & 0.19 & 0.43 & 0.29 & 0.017 & 0.091 & 1.07 & 8.49 & 0.29 \\
 
    \bottomrule
  \end{tabular}
\end{table}

\section{Derivation of the Cost Model}
\label{app:cost}

This appendix derives the quantities of \cref{sec:design:cost} with the
parameters of \cref{tab:models}. One multiplication and one addition count as
one FLOP each. The estimate covers one prefix reconstruction and omits what
the two paths share: the original source prefill, the FA path and the
subsequent generation.

\para{Replay.} The projections of a GDN layer map the hidden state of width
$d$ to queries, keys and values ($2048+2048+4096=8192$), to the output gate
(4096) and to the two state-control signals ($32+32=64$), and map the
4096-wide output back to $d$. Together they cost
$2d\,(8192+4096+64+4096)=2d\cdot16448$ FLOPs per position. The MLP has two
$d\!\rightarrow\!m$ projections and one $m\!\rightarrow\!d$ projection, $6dm$
FLOPs. Hence
\begin{equation}
  f(d,m)=2d\cdot16448+6dm,
\end{equation}
which is $225{,}771{,}520$ FLOPs for the 4B model and $436{,}731{,}904$ for
the 9B model. Replaying $k$ positions through 24 layers costs
\begin{equation}
  R_{4\mathrm{B}}(k)=24\,k\,f_{4\mathrm{B}}\approx5.4185\,k\ \text{GFLOPs},
  \qquad
  R_{9\mathrm{B}}(k)=24\,k\,f_{9\mathrm{B}}\approx10.4816\,k\ \text{GFLOPs}.
\end{equation}
These figures count the main matrix products of a layer. They exclude the
convolution, the state recurrence, normalization and activation. The GDN state
has the same size in both models, so the recurrence is a common term.

\para{Hidden-anchor mapper.} Each of the seven group entries applies a
$d_{\mathcal{S}}\times d_{\mathcal{T}}$ matrix to $k$ rows, about
$2kd_{\mathcal{S}}d_{\mathcal{T}}$ FLOPs. The product
$d_{\mathcal{S}}d_{\mathcal{T}}$ is the same in both directions, so
\begin{equation}
  M_{\mathrm{tgt}}(k)\approx14\,k\cdot2560\cdot4096\approx0.1468\,k\ \text{GFLOPs}.
\end{equation}

\para{GDN state mapper.} \Cref{eq:ckpt-map} applies two $128\times128$
products per head, $4\cdot128^{3}$ FLOPs, to 32 heads in 24 layers:
$M_{\mathrm{rec}}\approx24\cdot32\cdot4\cdot128^{3}\approx6.4425$ GFLOPs. The
structured affine mapping of all convolution buffers contributes
$M_{\mathrm{conv}}\approx0.2013$ GFLOPs under the same matrix-product count.
Therefore
\begin{equation}
  M_{\mathrm{src}}\approx M_{\mathrm{rec}}+M_{\mathrm{conv}}\approx6.6438\ \text{GFLOPs},
\end{equation}
independent of $k$. Mean subtraction and bias addition are omitted in both
mappers.

\para{Totals.} Substituting into \cref{eq:cost}:
\begin{align}
  \text{\fwd:}\quad & F_{\mathrm{src}}(k)=5.4185\,k+6.6438, & F_{\mathrm{tgt}}(k)&=10.6284\,k, \\
  \text{\bwd:}\quad & F_{\mathrm{src}}(k)=10.4816\,k+6.6438, & F_{\mathrm{tgt}}(k)&=5.5653\,k,
\end{align}
in GFLOPs. For every $k\ge2$ the path that replays on the 4B model has the
lower count.

\para{Transfer.} We assume BF16 hidden anchors, FP32 memory matrices and BF16
convolution buffers, and ignore token IDs, positions and metadata. \targetReplay
transfers the source anchors,
\begin{equation}
  B_{\mathrm{tgt}}(k)=7\,k\,d_{\mathcal{S}}\cdot2\ \text{bytes},
\end{equation}
which is $35{,}840\,k$ bytes ($0.0342\,k$\,MiB) from a 4B source and
$57{,}344\,k$ bytes ($0.0547\,k$\,MiB) from a 9B source. \sourceReplay transfers
$24\cdot32\cdot128\cdot128=12{,}582{,}912$ FP32 values (48\,MiB) and
$24\cdot8192\cdot4=786{,}432$ BF16 values (1.5\,MiB), so
$B_{\mathrm{src}}=49.5$\,MiB in both directions. Setting
$B_{\mathrm{tgt}}(k)=B_{\mathrm{src}}$ gives the crossover budgets
$k^{*}\approx1448$ for \fwd and $k^{*}\approx905$ for \bwd. These thresholds
depend on the stored precision, and both paths additionally transfer the same
FA cache, so they describe the GDN branch only.

\section{Protocol Details}
\label{app:protocol}

\subsection{Anchor Storage and Selection}
\label{app:protocol:anchors}

Each Qwen3.5 model has eight groups of three GDN layers, each followed by an
FA layer (\cref{tab:models}). The first group takes token embeddings,
leaving $G=7$ group entries whose anchors are stored in BF16. Page storage
retains four positions per 64-token page. At a hit of length $L$, it selects
the last $k$ available zero-based positions $p<L$ satisfying
$p\bmod64\in\{60,61,62,63\}$. Tail storage retains the last 512 consecutive
positions and selects the suffix of up to $k$ positions ending at $L-1$,
provided that the required suffix remains in the retained window. Short
prefixes use all available anchors when fewer than $k$ exist. Both paths use
the same ordered positions.

Each retained position costs $7d_{\mathcal{S}}\cdot2$ bytes: 35\,KiB for a
4B source and 56\,KiB for a 9B source. The page anchors thus average 2.1875
and 3.5\,KiB per input token; the 512-position tail occupies 17.5 and
28\,MiB, respectively. These figures exclude FA entries, token IDs and
metadata.

\subsection{Mapper Calibration and Storage Precision}
\label{app:protocol:numerical}

\para{Mapping and storage.} All main results use one implementation. At each
of the eight corresponding FA layers, separate affine maps convert keys and
values into the target's representation, preserving compatibility with its
positional encoding at the original positions (\cref{sec:design:fa}). The
installed FA cache uses BF16.

For the GDN state mapper, $d_v=d_k=128$, so both factors in
\cref{eq:ckpt-map} are $128\times128$. Convolution buffers use a structured
affine map. Hidden anchors are stored in BF16. The GDN state uses BF16
convolution buffers and FP32 memory matrices, as assumed in \cref{app:cost}.
A complete GDN state occupies 49.5\,MiB.

\para{Mapper calibration.} All mappers are calibrated offline on paired
source and target representations, with held-out validation used for model
selection. For GDN calibration, examples with overlapping text segments in
the evaluation sources are filtered out, and related documents are grouped
to prevent leakage between training and validation splits.

GDN state maps are fitted on paired full source and target states using
regularized squared error, with regularization selected per layer and head
by held-out state error. Hidden-anchor maps minimize regularized entry-wise squared
error, with regularization selected by validation entry MSE independently for
each direction, geometry, budget and group. No task-score or KL optimization
is used.

For FA calibration, a question-level overlap check against the evaluation
sources found no exact question matches. All maps remain fixed during
evaluation.

\subsection{Evaluation Protocols}
\label{app:protocol:evaluation}

\para{Quality.} Each of the 360 method cells has 200 records, 72{,}000
generations in total. Of these, 69{,}600 were generated in the main run and
2{,}400 (the first 20 records of each $k=64$ cell) were carried over from an
earlier run of the same implementation. The Full scores are the target
model's mean scores from an earlier evaluation run; the scorer was not
re-run. The bootstrap resamples inputs with a fixed seed.

\para{Efficiency.} The 288 timed conditions comprise 576 path measurements.
Of the conditions, 176 were measured in the main run and 112 were carried over
from an earlier run of the same implementation (the synthetic $k=64$ and
$k=256$ conditions and the real-input $k=64$ conditions). Differences across
budgets therefore include run-to-run variation. Each model occupies one GPU.
Target prefill was measured in a separate run on the eight synthetic
direction--length conditions: the input resides on the device, the cache is
empty at every repetition, and the timer covers the forward pass of the text
model until the KV and GDN state is ready, excluding model loading,
tokenization, input movement, the output head and decoding. The speedup of
\cref{tab:speedup} is computed per geometry and then summarized by the median.
Synthetic FA entries and anchors are random tensors and serve to measure
shape-determined cost; they carry no evidence about semantic fidelity.

\para{Joining quality and latency.} \Cref{tab:representative} and
\cref{fig:tradeoff} attach to each quality condition the synthetic latency
with the same direction, nominal prefix length, geometry and budget. The 180
quality conditions thus share 48 timing conditions, and the pairing does not
represent a measurement of quality and latency on the same input or
deployment.

\end{document}